\documentclass[pdflatex,sn-nature,iicol]{sn-jnl}
\usepackage{graphicx,amsmath,amssymb,booktabs,multirow,xcolor,textcomp,microtype}
\usepackage[T1]{fontenc}
\usepackage{lmodern}
\usepackage[scaled=0.92]{helvet}
\newcommand{\clytia}{\textit{Clytia}}
\setcitestyle{super,open={},close={},comma,sort&compress}

\hypersetup{pdftitle={Testing frontier AI models as a replacement for human annotators of microscopy video},pdfauthor={Leonidas Zimianitis, Dushan N. Wadduwage}}

\begin{document}

\title[Frontier AI models as annotators of microscopy video]{Testing frontier AI models as a replacement for human annotators of microscopy video}

\author[1]{\fnm{Leonidas} \sur{Zimianitis}}
\author*[1,2,3]{\fnm{Dushan N.} \sur{Wadduwage}}\email{dwadduwa@odu.edu}
\affil[1]{\orgdiv{Department of Computer Science}, \orgname{Old Dominion University}, \orgaddress{\city{Norfolk}, \state{VA} \postcode{23529}, \country{USA}}}
\affil[2]{\orgdiv{School of Data Science}, \orgname{Old Dominion University}, \orgaddress{\city{Norfolk}, \state{VA} \postcode{23529}, \country{USA}}}
\affil[3]{\orgdiv{Department of Physics}, \orgname{Old Dominion University}, \orgaddress{\city{Norfolk}, \state{VA} \postcode{23529}, \country{USA}}}

\abstract{Automatic trackers for microscopy are tested and fine-tuned on ground-truth tracks, usually made by human annotators. This annotation takes hours, laboratories must often create or retune annotation pipelines for new data, and even then annotators disagree. Here we show that a frontier AI model can click on targets in an annotator's place. In four recordings of the jellyfish \textit{Clytia hemisphaerica}, this model, Claude Opus 5.6, clicked as accurately as a person. Both clicked in the same frames, and the model's 339 clicks were as close to a separate manual annotation as the person's clicks were. Next, the model worked alone on these recordings, and a person gave at most the starting point of each target. It stayed on 23 of 24 targets in at least 95\% of the frames, and on the same 23 in a second run. Automatic trackers ranked in much the same order whether we scored them against the model's tracks or against the manual annotation. In one publicly available recording of dividing cells, the model followed one daughter after each division and stayed on this line of descent in 99\% of the frames. It missed faint tails in a recording of sperm cells and, in one run on a swimming jellyfish, confidently followed a look-alike organ. A person must still choose the targets and, because of such errors, check the tracks.}

\maketitle

\section*{Introduction}

Automatic trackers for microscopy need ground-truth tracks for tuning, training and testing\cite{chenouard2014,maska2023}. In such a track, a person has usually marked or corrected the position of a target from frame to frame. Making these tracks is slow. In one study, trained annotators needed two to three hours to follow a single cell and all its descendants\cite{ker2018}. Many kinds of data also have no reliable pipeline that leads from the recording to finished tracks. Laboratories typically run an automatic tracker and correct its output by hand\cite{zimianitis2026}. Because each tracking algorithm falls short in some experiments\cite{fukai2023}, they must often chain and retune several tools for their own data\cite{zimianitis2026}. The resulting pipelines often break on dim, blurred or deforming targets\cite{zimianitis2026}, and a single error can force a person to correct hundreds of later frames\cite{padovani2022}. Even then, two people may disagree on where a target is. When we compared two annotators, their positions agreed to within a pixel on sharp recordings but were about 25 pixels apart, on average, on sperm cells\cite{zimianitis2026}.

\begin{figure*}[t]
\centering
\includegraphics[width=\textwidth]{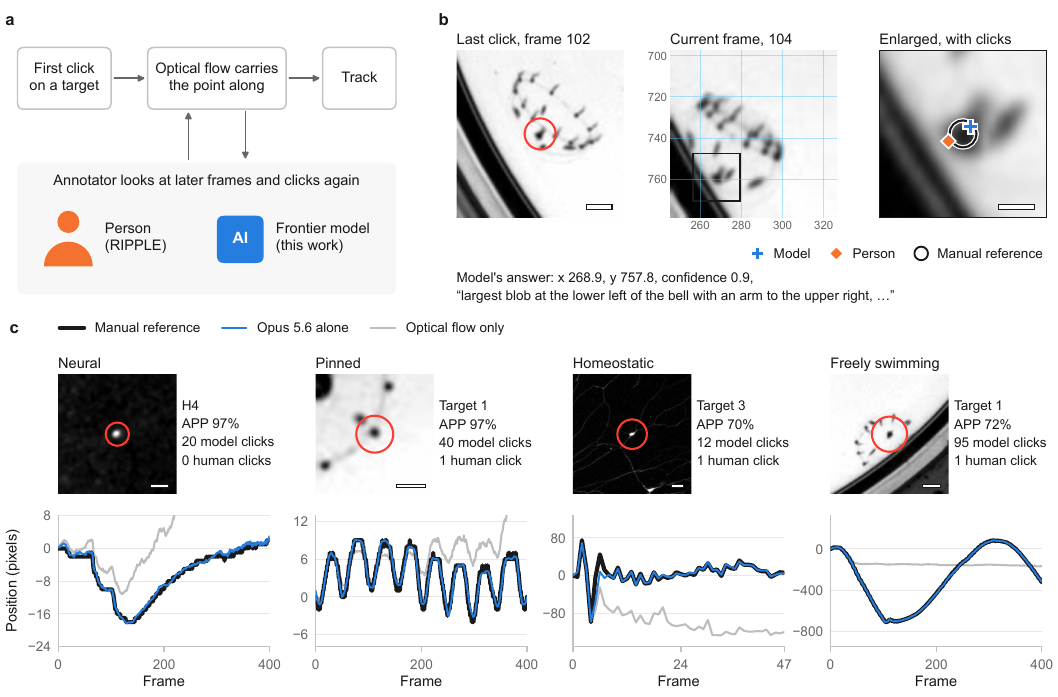}
\caption{\textbf{A frontier AI model clicks in place of a person.} \textbf{a}, Annotation with sparse clicks. The first click starts a track, optical flow carries the point from frame to frame, and further clicks correct the track where it has left the target. A person places these further clicks in RIPPLE, and a frontier AI model places them in this work. \textbf{b}, An example click of Claude Opus 5.6 on Freely swimming \clytia{}. The model saw its last click (red ring), the current frame with a coordinate grid, and three further panels (Supplementary Fig.~1). The image on the right enlarges the boxed region, and we added its marks afterwards. Scale bars, 20 pixels, and 5 pixels in the enlarged region. \textbf{c}, Targets that the model tracked alone, one per recording of the jellyfish \clytia{}. From left to right, they are a neuron during activity (Neural, neuron H4), an organ of a pinned animal (Pinned), a neuron over 16~h (Homeostatic) and an organ of a swimming animal (Freely swimming). We show the target of median accuracy or, on Neural and Homeostatic \clytia{}, the better of the two middle ones. Images show the target (red ring) in its first frame. Scale bars, from left to right, 10, 10, 50 and 20 pixels. Curves show the position of the target along the axis of larger motion, relative to the start. The curve of optical flow ends where it leaves the panel. APP, average point precision, the percentage of frames in which a track lies within a given distance of the reference, averaged over distances of 1, 2, 4, 8 and 16 pixels.}
\label{fig:one}
\end{figure*}

To ease manual annotation, we built the tool RIPPLE, which reduces it to sparse corrections\cite{zimianitis2026} (Fig.~\ref{fig:one}a). After one click on a target, RIPPLE moves the point from frame to frame with optical flow, the estimated motion of the image between frames\cite{kroeger2016}. The annotator adds a click wherever the track leaves the target. RIPPLE takes 3 to 25 times fewer clicks than annotating every frame, yet a person must still watch each track and correct it. On a swimming jellyfish, for example, three targets in 400 frames took 352 clicks\cite{zimianitis2026}.

Some annotation tasks are already done by large AI models. One such model labelled text more accurately than crowd workers\cite{gilardi2023}. The most capable models, often called frontier models, read images as well as text. They fix some segmentation errors in connectomics\cite{brown2025}. Smaller models that also read images and text, some of them fine-tuned, repair the output of an object tracker in videos of everyday scenes\cite{bundele2026}. In recent preprints, frontier models placed keypoints, that is, marks on body parts, as consistently as individual annotators on single images of mice\cite{kawakita2026}, and a general-purpose model came within a few pixels of human labels on images of flies\cite{shaevitz2026}.

For a ground-truth track, however, labels on single images are not enough. The annotator must follow one target through hundreds of frames, often among look-alikes that a written description cannot tell apart, and must place each click within a pixel or two. Such tasks are still hard for many AI models. In a benchmark from 2024, the frontier models of the time matched points between images far less reliably than people\cite{fu2024}. In another, from 2026, models had to link difficult cells between frames. All 13 open-weight models, which anyone can download, did worse than a rule that simply picks the closest cell, and only six of nine frontier models did better\cite{theodoro2026}.

Here we show that a frontier model, Claude Opus 5.6, can nevertheless click in an annotator's place (Fig.~\ref{fig:one}b). For each click, the model sees the current frame and an image of the target at the model's previous click, and answers with coordinates and a confidence. Because even two people may disagree, we ask whether the model comes as close to a second annotator as a person does. The model and the person clicked in the same frames, and we measure how far the clicks of each are from the second annotator's tracks, which we call the manual reference. On four jellyfish recordings, the model clicked as accurately as the person. When it worked alone and a person gave at most the starting point of each target, it stayed on target in at least 95\% of the frames for 23 of 24 targets. When we ranked automatic trackers with its tracks instead of the manual reference, the order was much the same. In one publicly available recording of dividing cells, the model followed a single line of descent from each starting cell and stayed on it in 99\% of the frames. A person still chooses the targets, annotates the faint ones that the model mostly missed, such as sperm tails, and checks the model's tracks.

\section*{Results}

\subsection*{The model clicks as accurately as a person on jellyfish}

In the RIPPLE study\cite{zimianitis2026}, a person had used sparse clicks to follow targets in microscopy recordings. We first replaced this person click for click, so that Claude Opus 5.6 clicked at the same frames instead (Fig.~\ref{fig:one}b). Each track still started from the person's first click, and optical flow carried the point from one click to the next (Methods). After a short task text, the model received one view for each click. This view showed a window of the current frame around the track, together with images of the target at the first click and at the model's last click. The model answered with coordinates and a confidence between 0 and 1, or it reported the target as invisible. We compared both sets of clicks with the manual reference, in which the second annotator had marked the target, without optical flow, in nearly every frame that showed it.

We used four recordings of the jellyfish \textit{Clytia hemisphaerica}\cite{weissbourd2021} from the RIPPLE study. Two of them show neurons, one during activity (Neural) and one over 16~h (Homeostatic). The other two show a whole animal, and the targets are organs such as the mouth, a gonad or a tentacle bulb. The animal is pinned in place (Pinned) or swims freely (Freely swimming). This test used 18 targets that the person had followed (Table~\ref{tab:one}), namely two neurons on Neural, ten on Homeostatic, and three organs each on Pinned and Freely swimming \clytia{}. On Neural, Pinned and Homeostatic \clytia{}, we compared all clicks after the first, except one on Pinned \clytia{} in a frame without a reference position. On Freely swimming \clytia{}, our analysis plan (Methods) had limited the comparison to 39 clicks per target after the starting click. The comparison therefore covers less than half of this recording and ends, depending on the target, between frames 90 and 191 of 400. A fifth recording, of sperm cells, shows where the model fails, and we return to it below.

\begin{table*}[t]
\caption{\textbf{Accuracy of clicks and tracks, and number of human clicks, on each recording}}\label{tab:one}
\scriptsize\setlength{\tabcolsep}{5.5pt}
\begin{tabular}{@{}lccccc@{}}
\toprule
 & Neural & Pinned & Homeostatic & Freely swimming & Sperm QPM \\
Targets & neurons & organs & neurons & organs & points on cells \\
Frames & 400 & 400 & 48 & 400 & 400 \\
Target width (pixels) & 4 & 4 & 40 & 12 & 12 \\
\midrule
\multicolumn{6}{@{}l}{\textbf{Click for click, at the person's frames}} \\
Targets / clicks compared & 2 / 73 & 3 / 112 & 10 / 37 & 3 / 117 & 6 / 97 \\
Distance before the click (pixels) & 2.09 & 1.71 & 21.6 & 3.68 & 78.4\textsuperscript{a} \\
Distance, person's click (pixels) & 0.42 & 0.41 & 3.75 & 1.15 & 13.6\textsuperscript{a} \\
Distance, Opus 5.6 (pixels) & 0.37 & 0.34 & 2.12 & 0.79 & 61.1\textsuperscript{a} \\
On target, person's click (\%) & 99 & 100 & 97 & 100 & 48 \\
On target, Opus 5.6 (\%) & 99 & 100 & 100 & 100 & 24 \\
APP, person's clicks & 93.5 & 96.5 & 63.2 & 78.6 & 37.3 \\
APP, Opus 5.6 & 93.5 & 96.3 & 62.5 & 82.2 & 35.1 \\
APP, Sonnet 5.6 & 93.5 & 96.4 & 60.7 & 69.9 & -- \\
APP, Haiku 5.5 & 47.5 & 86.2 & 48.4 & -- & -- \\
APP, better rule & 53.9 & 69.0 & 42.5 & 27.3 & 27.3 \\
APP, reference clicks & 93.9 & 96.2 & 66.4 & 85.1 & 66.1 \\
\midrule
\multicolumn{6}{@{}l}{\textbf{Model alone, at fixed intervals}} \\
Targets / model views & 8 / 160 & 3 / 120 & 10 / 120 & 3 / 300 & -- \\
Human starting points & 2 & 3 & 10 & 3 & -- \\
APP, Opus 5.6 & 93.8 & 97.3 & 66.8 & 71.5 & -- \\
 & [90.6, 96.7] & [96.6, 98.0] & [60.7, 72.4] & [66.4, 76.5] & -- \\
APP, Opus 5.6, second run & 93.7 & 97.2 & 67.0 & 70.9 & -- \\
APP, Sonnet 5.6 & 93.7 & 97.0 & 67.5 & 34.8 & -- \\
APP, optical flow only & 34.6 & 35.0 & 30.0 & 2.7 & -- \\
APP, better rule & 79.7 & 78.0 & 51.1 & 10.3 & -- \\
APP, reference clicks & 93.7 & 97.6 & 73.7 & 74.6 & -- \\
Targets kept, Opus 5.6 & 8 & 3 & 10 & 2 & -- \\
Frames off target, Opus 5.6 (\%) & 1.1 & 0.0 & 0.6 & 2.7 & -- \\
\midrule
\multicolumn{6}{@{}l}{\textbf{Person with RIPPLE, whole stored tracks}} \\
APP / human clicks & 95.4 / 75\textsuperscript{b} & 96.9 / 116 & 64.1 / 47 & 75.6 / 352 & 25.2 / 529 \\
\botrule
\end{tabular}

\par\vspace{4pt}\begin{minipage}{\textwidth}\footnotesize\raggedright
Distance, mean distance from the manual reference. On target, within one target width of it. Kept, on target in at least 95\% of the frames. Distance before the click, mean distance of the model's track from the reference just before each click. APP, average point precision (\%). One program rebuilt all tracks through the clicks; only the last row scores the tracks that RIPPLE had stored. On Freely swimming \clytia{} and Sperm QPM, the click-for-click scores cover only the frames up to the last compared click and should not be set against the whole-recording scores below. Better rule, the more accurate of two simple rules at the same frames. Reference clicks, tracks through the reference positions at the same frames. Dashes mark tests that we skipped. We computed the differences in the text before rounding. Brackets give 95\% intervals from bootstrap resamples of targets. QPM, quantitative phase microscopy. \textsuperscript{a}Over the 67 frames in which the model placed a click; over all 97, the person's clicks lay 17.8 pixels away. \textsuperscript{b}Two of the eight neurons.
\end{minipage}
\end{table*}

To judge whether a position is on its target, we use the target width, the approximate width of a target in the image. It is 4 pixels on Neural and Pinned, 40 on Homeostatic and 12 on Freely swimming \clytia{}. A position is on target when it lies within one target width of the reference. A target counts as lost when its track is off target in more than 5\% of the frames, even if the track returns to it later, and as kept otherwise.

\begin{figure*}[t]
\centering
\includegraphics[width=\textwidth]{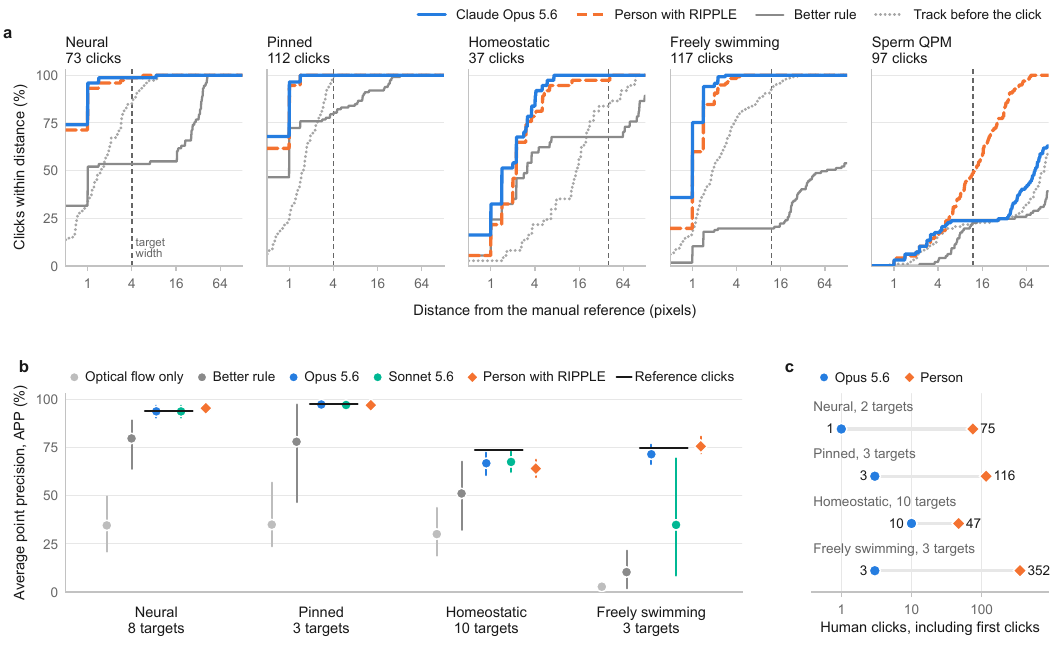}
\caption{\textbf{On four jellyfish recordings, the model clicks as accurately as a person and tracks on its own.} \textbf{a}, Percentage of clicks within a given distance of the manual reference when Claude Opus 5.6 clicked at the frames where a person had clicked in RIPPLE. The last panel shows sperm cells (QPM, quantitative phase microscopy), where the model often missed. Dotted lines, the model's track in the same frames before its click. Better rule, the more accurate of two simple rules at the same frames. A frame that the model or the rule skipped counts as a miss. Dashed vertical lines mark one target width. \textbf{b}, Accuracy of tracks when the model clicked at fixed intervals and worked alone after the start. Black lines show the reference clicks, that is, tracks through the reference positions at the same frames; they indicate what this spacing of clicks allows. The person's RIPPLE tracks cover two of the eight neurons and all other targets. Vertical lines show 95\% intervals from 10,000 bootstrap resamples of targets. APP, average point precision. \textbf{c}, Number of human clicks, first clicks included, in the tracks of Opus 5.6 and in the person's tracks, for the 18 targets that the person also annotated. One of the two tracks of Opus on Neural \clytia{} needed no human click, because it started from a position that Claude Opus had marked before this test.}
\label{fig:two}
\end{figure*}

On all four jellyfish recordings, the model clicked as accurately as the person (Fig.~\ref{fig:two}a and Table~\ref{tab:one}). On average, its 339 compared clicks were 0.37 pixels from the reference on Neural \clytia{} (the person's 0.42), 0.34 on Pinned (0.41), 2.12 on Homeostatic (3.75) and 0.79 on Freely swimming \clytia{} (1.15). The model's average was thus lower on all four recordings, but the 95\% interval of the difference excludes zero only on Pinned and Freely swimming \clytia{} (Supplementary Table~3). On Pinned \clytia{}, as on Neural, the difference is far below one pixel and carries little weight, because nearly all reference positions fall on whole pixels. On Homeostatic \clytia{}, one frame accounts for two thirds of the difference. The microscope recorded this frame in tiles, one cell appears in two neighbouring tiles, and the person clicked the copy that lies 42 pixels from the reference. On 14 of the 17 targets that the person had clicked more than once, the model's clicks were closer to the reference, on average, than the person's. The model differed from the person about as much as the second annotator did, because the person's clicks were about as far from the model's clicks as from the reference (Supplementary Table~2). The model's clicks also removed most of the drift of optical flow, which was on average 1.7 to 21.6 pixels just before each click, depending on the recording.

Tracks through the model's clicks were as accurate as tracks through the person's clicks. We score a track by average point precision (APP), the percentage of frames in which it lies within a given distance of the reference, averaged over distances of 1, 2, 4, 8 and 16 pixels\cite{doersch2022}. The two sets of tracks scored within one point of each other on Neural, Pinned and Homeostatic \clytia{}, and the model's tracks scored 3.5 points higher on Freely swimming \clytia{} (Supplementary Table~3). For comparison, we also ran two simple rules at the same frames. The nearest-spot rule clicks the spot of the right size that lies nearest to the current track, and the template rule clicks the best match to the image around the first click. On each of the four recordings, the better of the two rules scored 20 to 55 points lower than the model (Table~\ref{tab:one}).

Two cheaper models lost targets in the same test. Claude Sonnet 5.6 matched Opus on Neural and Pinned \clytia{} but lost one of the ten targets on Homeostatic and one of the three on Freely swimming \clytia{}. Claude Haiku 5.5, tested only on Neural, Pinned and Homeostatic \clytia{}, lost targets on all three. We had set both models to reason less than Opus before each answer, so these differences may also reflect that setting.

\subsection*{The model tracks on its own}

In the click-for-click test, the person had still chosen the frames. Next, the model worked alone, and a person gave at most the starting point of each target. This test covered 24 targets, the same 18 as before and six more neurons on Neural \clytia{}, which we compare with the manual reference only. For 17 of the 18 earlier targets, the track started from the person's first click. The remaining one, a neuron on Neural \clytia{}, and five of the six new neurons started from marks that Claude Opus had placed before this test (Methods), so these six tracks needed no human click. The sixth new neuron, H5, started from a position of the manual reference. The model received the same task text as before and clicked every 4 to 20 frames, at an interval that we had fixed for each recording (Figs.~\ref{fig:one}c and \ref{fig:two}b).

The model's tracks reached an APP of 93.8 on Neural, 97.3 on Pinned, 66.8 on Homeostatic and 71.5 on Freely swimming \clytia{} (Table~\ref{tab:one} and Supplementary Table~4). To see how accurate a track can be with clicks this far apart, we also rebuilt the tracks with every click placed on the reference position in the same frame. We call this control the reference clicks. On every recording, the model came within 7 points of them, and the better of the two simple rules scored 14 to 61 points lower than the model.

We also scored 10 or 11 automatic trackers on each recording without correcting their tracks (Supplementary Table~5). The best tracker came close to the model only on Pinned \clytia{}, where it reached an APP of 96.3 against the model's 97.3. The gap was wider on Neural \clytia{} (83.5 against 93.7 over the seven neurons that every tracker covered) and widest on Homeostatic (43.5 against 66.8) and Freely swimming \clytia{} (14.1 against 71.5).

The model had its lowest score on Homeostatic \clytia{}, mostly because its tracks and the manual reference mark different points within a cell body 40 pixels wide, and APP counts only distances up to 16 pixels. When we moved the points of the model's tracks and of the reference to the centre of the nearest spot, the APP rose from 66.8 to 96.9 (Supplementary Table~9).

The model kept 23 of the 24 targets until the manual reference ended (Supplementary Fig.~2). The one that it lost was target 3 on Freely swimming \clytia{}, which vanished behind the wall of the dish for 71 frames. The model reported it as invisible, but the view, which follows the track, stayed at the wall while the animal swam on. The track therefore missed all 11 later reference positions. With nine earlier misses, it was off target in 6.3\% of the frames with a reference position, above the limit of 5\%. The person also lost this target, because the person's track, which had no click after frame 293, was off target in 5.3\% of these frames. Target 2 on the same recording also vanished but counts as kept, because its track stayed on target until the reference ended at frame 289. From frame 292 on, the model reported it as invisible. With a stricter limit of half a target width, the model would have kept only 15 of the 24 targets, but even the reference clicks would have kept only 16 (Methods).

A second run of Opus kept the same 23 targets and scored within 0.6 points of the first on all four recordings (Supplementary Table~4). In this run, the model found target 3 again when it reappeared from behind the wall. Earlier in the recording, however, it had followed a look-alike organ for six views before it corrected itself. Its clicks in these views were 9 to 22 pixels from the reference, so with a target width of 12 pixels, two of them still count as on target and four as off target. With its track off target in 7.9\% of the frames, the model lost target 3 in this run as well (Supplementary Note~4). Sonnet 5.6 scored within 0.7 points of the first run of Opus on Neural, Pinned and Homeostatic \clytia{} but lost two of the three targets on Freely swimming \clytia{}.

On the 18 targets that the person had also followed, Opus needed 17 human clicks in its first run, and the person needed 590 (Fig.~\ref{fig:two}c). The model's tracks reached an APP of 97.3 against the person's 96.9 on Pinned, 66.8 against 64.1 on Homeostatic and 71.5 against 75.6 on Freely swimming \clytia{}. The person's scores here are for the whole tracks stored in RIPPLE (last row of Table~\ref{tab:one}). On the two neurons of Neural \clytia{} that both had followed, the model's tracks reached 88.5 against the person's 95.4. The spacing of the clicks explains this gap, because even reference clicks at the model's frames reached only 88.4.

The starting point can also come from a model. Claude Opus had marked every neuron that it saw in the first frame of Neural \clytia{}, and we used the manual reference to find out which of our targets carried a mark. The six tracks that started from these marks reached an APP of 95.8, against 95.6 for reference clicks at the same frames.

In both runs on the four jellyfish recordings, Opus 5.6 took 5 to 22~s and cost US\$0.04 to 0.13 per view at list prices (Supplementary Table~8). The person with RIPPLE took 5 to 7~s per click. On Freely swimming \clytia{}, three sessions of the model ran in parallel, one per target. The longest took 44~min in the first run and 53~min in the second, somewhat longer than the person (41~min). On Neural \clytia{}, four parallel sessions annotated the eight neurons in 4.4~min.

\subsection*{The model follows cells through their divisions}

\begin{figure*}[t]
\centering
\includegraphics[width=\textwidth]{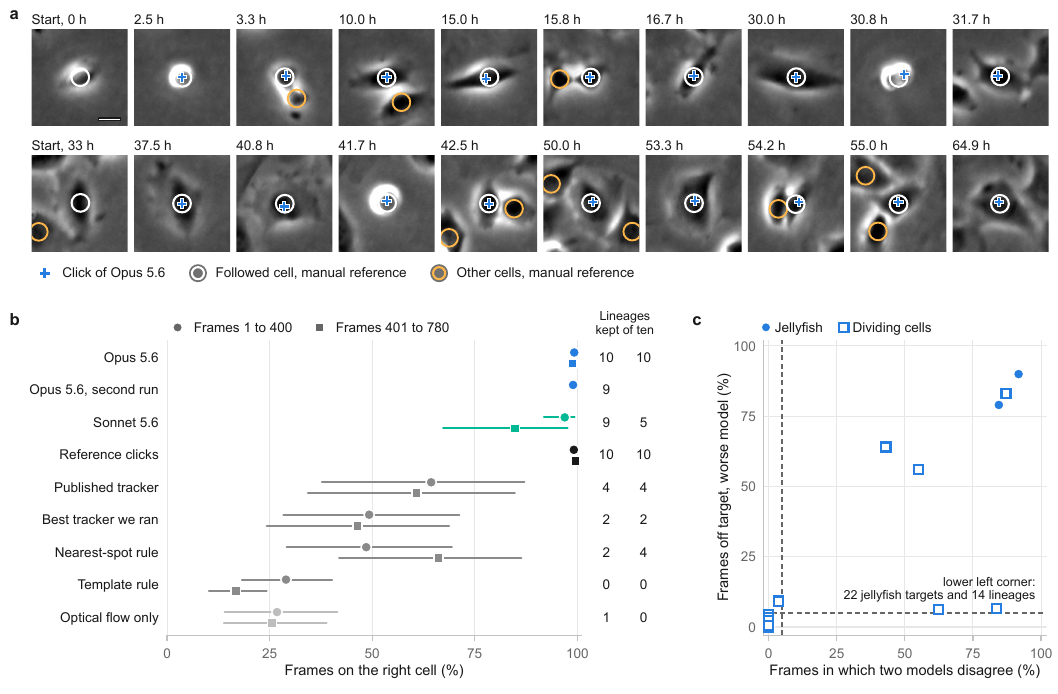}
\caption{\textbf{The model follows dividing cells in an open recording.} \textbf{a}, Two lineages of C2C12 muscle precursor cells that Claude Opus 5.6 followed alone, L5 in the first part of the recording (frames 1 to 400, top) and L15 in the second (frames 401 to 780, bottom). We show the lineage with the most divisions in each part and, among equals, the one with the closest neighbours. Rings mark the manual reference of the followed cell and of all others. We cropped the images of Ker et al.\cite{ker2018} (CC BY 4.0) and added the marks. Scale bar, 20~\textmu m. \textbf{b}, Percentage of frames on the right cell in the two parts of the recording. A frame counts as right when the nearest marked cell belongs to the followed line of descent and lies within one target width of the track (13 pixels, 17~\textmu m). Horizontal lines show 95\% intervals from 10,000 bootstrap resamples of lineages. We count a lineage as kept when its track is on the right cell in at least 95\% of the frames. Trackers follow the cell from frame to frame; rules click only in the model's frames, and optical flow carries the point in between. Published tracker, the automatic tracks that come with the recording. Best tracker we ran, the nearest-spot tracker, which moves to the nearest spot within one target width. Nearest-spot rule, clicks the nearest spot. Template rule, clicks the best match to the image around the first click. Reference clicks, tracks through the reference positions at the model's frames. The second run covers only the first part. \textbf{c}, Disagreement between two models as a sign of a lost track. Each symbol marks one target that Opus 5.6 and Sonnet 5.6 each followed alone. The horizontal axis gives the percentage of frames in which their two tracks were more than one target width apart. The vertical axis gives the percentage of frames in which the worse of the two tracks was off target or, for the dividing cells, off the right cell. Dashed lines mark 5\%.}
\label{fig:three}
\end{figure*}

The jellyfish recordings show a single species and contain no dividing cells. We therefore let the model work alone on a publicly available recording of dividing muscle precursor cells (C2C12)\cite{ker2018}, which we call the open recording. In this recording, which covers 65~h, trained annotators had marked every cell by hand in about every fourth frame, and their software had filled in the positions in between (Methods). They had also linked each daughter to its mother. We use this annotation as the manual reference. We tested 20 lineages (two in Fig.~\ref{fig:three}a). Each starts from one cell and continues, at every division, with only one of the two daughters. Ten lineages (L1 to L10) are in the first part of the recording, frames 1 to 400, in which the number of cells grows from 31 to 100. The other ten (L11 to L20) are in the second part, frames 401 to 780, in which the number grows from 101 to 267. Each track started at the reference position in the first frame of its part, and the model clicked every ten frames. We had told the model to follow the upper daughter after a division, that is, the one that lies higher in the image.

We score a track by the percentage of frames in which it is on the right cell. After a division, we accept either daughter, although we had asked for the upper one. To do so, we compare the track with every line of descent from its starting cell and use the line that matches best. The track is on the right cell in a frame when the marked cell nearest to it belongs to this line and lies within 13 pixels, about the width of a cell body. If this holds in at least 95\% of the frames, we count the lineage as kept. To pass a division, the track must be on the right cell in the clicked frames just before and just after it.

By these measures, Opus kept all 20 lineages and passed 26 of 27 divisions (Fig.~\ref{fig:three}b, Supplementary Table~6 and Supplementary Fig.~3). It was on the right cell in 99.0\% of the frames (99.2\% in the first part and 98.8\% in the second), against 99.2 and 99.6\% for the reference clicks. The one division that Opus did not pass is in lineage L13. The model's first click after this division fell midway between the two daughters, and from the next click on, the model followed the upper one.

The task text had asked for the upper daughter, and the model took this daughter after 24 of the 26 divisions that it passed. Both exceptions lie in lineage L20 (Supplementary Note~4). At the first of these divisions, the two daughters lay almost level in the next frame that the model clicked. It followed the lower one from then on, with a confidence of at most 0.65, and again took the lower daughter when that cell divided. When only the upper daughter counts, the model was on the right cell in 94.4\% of all frames and kept 19 lineages (Supplementary Table~6).

In a second run, which covered only the first part, Opus was on the right cell in 99.0\% of the frames and passed all 15 divisions. It lost one lineage, because it clicked near the border of two touching cells early in the track (Supplementary Note~4). In both runs, Opus needed at most 6.8~min per lineage (Supplementary Table~8). Sonnet 5.6 came close to Opus in the first part, where it reached 96.9\% and lost one lineage, but reached only 84.8\% in the second, where it lost five (Supplementary Table~6). Opus scored lower than here on two other recordings of dividing cells, whose data we may not yet use in public (Discussion).

The two simple rules and the automatic trackers lost most lineages (Fig.~\ref{fig:three}b and Supplementary Table~6). The better of the two rules, the nearest-spot rule, was on the right cell in 48.6 and 66.2\% of the frames in the two parts. Uncorrected optical flow, one of the trackers, reached 26.8 and 25.6\%. The recording also comes with automatic tracks from about 2010, which reached 64.4 and 60.8\%. For five of the 20 lineages, none of these tracks starts within 13 pixels of the starting cell, so these five count as lost (Supplementary Note~4).

\subsection*{The model's tracks give much the same ranking of trackers as manual tracks do}

\begin{figure*}[t]
\centering
\includegraphics[width=\textwidth]{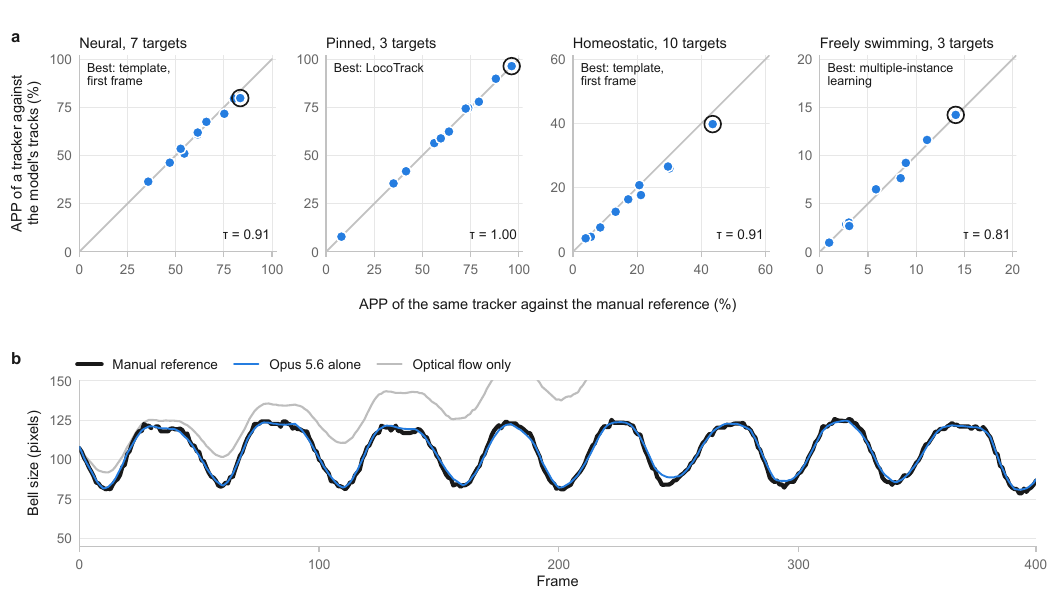}
\caption{\textbf{Tracker rankings and bell size are similar for the model's tracks and the manual reference.} \textbf{a}, Accuracy of automatic trackers against the manual reference and against the tracks that Claude Opus 5.6 made alone. Each point marks one tracker, and grey lines mark equal scores. Rings mark the best tracker, which is the same under both references. APP, average point precision. $\tau$, Kendall's rank correlation. On Neural \clytia{}, the scores are for the seven neurons that every tracker had covered. \textbf{b}, Bell size of Pinned \clytia{}, the sum of the distances between three organs. The curve of optical flow is cut off where it leaves the panel.}
\label{fig:four}
\end{figure*}

One use of ground truth is to show which tracker works best on a recording. We therefore scored the 10 or 11 automatic trackers on each jellyfish recording twice, once against the manual reference and once against the tracks that the model had made alone (Fig.~\ref{fig:four}a). On average, the two APP scores of a tracker differed by 0.3 to 1.8 points, depending on the recording, and the trackers came in nearly the same order both times. Kendall's rank correlation $\tau$ (1 for the same order) was 0.91 on Neural, 1.00 on Pinned, 0.91 on Homeostatic and 0.81 on Freely swimming \clytia{}, where every tracker had an APP below 15. With the person's RIPPLE tracks in place of the model's, $\tau$ was 1.00 on Pinned, 0.91 on Homeostatic and 0.90 on Freely swimming \clytia{} (Supplementary Table~5). On Neural \clytia{}, the person's tracks cover only two of the seven neurons.

On each recording, the same tracker came first against the manual reference and against the model's tracks. On Neural and Homeostatic \clytia{}, this was template matching, which looks in every frame for the best match to the target in the first frame. The neural network LocoTrack\cite{cho2024} came first on Pinned \clytia{}, and multiple-instance learning, which learns to recognize the target as it tracks, came first on Freely swimming \clytia{}. The choice was close on Neural \clytia{}, where the two best trackers were 3.3 points apart against the manual reference and only 0.3 against the model's tracks. However, even tracks with errors can give a similar order. Sonnet 5.6 had lost two of the three targets on Freely swimming \clytia{}, and ranking the trackers against its tracks still gave a rank correlation of 0.76.

The model's tracks also reproduced a measure of behaviour, the size of the bell. On Pinned \clytia{}, the distances between three organs follow the bell as it contracts, so we took their sum as the bell size (Fig.~\ref{fig:four}b). The bell size from the model's tracks matched that from the manual reference with a root-mean-square difference of 1.7 pixels over a range of 47 pixels ($r=0.995$). For the person's RIPPLE tracks, this difference was 2.0 pixels ($r=0.991$).

The model did less well on calcium traces, the brightness of each neuron over time. On the two neurons of Neural \clytia{} that the person had also tracked, the traces from the model's tracks correlated with those from the manual reference at 0.57, against 0.77 for the person's, so this use needs further tests (Supplementary Note~3).

\subsection*{Where the model still needs a person}

The model missed faint targets. We ran only the click-for-click test on Sperm QPM, a recording of swimming sperm cells by quantitative phase microscopy, and used at most the first 20 clicks on each target (Fig.~\ref{fig:two}a). For the two sperm heads, this gave 22 clicks to compare, and the model and the person each placed all of them on target. The other four targets lie on faint tails, at the middle or at the tip. On these tails, the person hit the target in 25 of 75 frames, and the model hit it in one. In 30 of these frames, the model reported the target as invisible, and in the other 45, its confidence stayed at or below 0.5. We had not told the model whether to click the middle or the tip, so both the instruction and the faint image may explain these misses. Human annotators also disagree most on this recording. In the RIPPLE study, which compared all of the person's clicks, the average distance from the manual reference was about 25 pixels\cite{zimianitis2026}, twice the target width of 12 pixels. We can therefore compare the person and the model only coarsely here.

The model also erred with high confidence. We call a click wrong when it lies off target or, on the dividing cells, off the right cell. Working alone on the jellyfish recordings and the open recording, Opus placed 2,351 clicks in frames with a reference position over its first and second runs. Ten of them were wrong, and for nine of these it stated a confidence of 0.75 to 0.90. Four were on the look-alike organ that Opus had followed in its second run, two on the brighter lobe of a stretched cell on Homeostatic \clytia{}, and four on the dividing cells (Supplementary Note~4). When only the upper daughter counts, 33 more clicks on lineage L20 were wrong, but these came with a lower confidence of 0.47 to 0.65. In its single run on the same targets, Sonnet 5.6 placed 129 wrong clicks and stated a confidence of 0.7 or more for 77 of them.

When a recording has no manual reference, two signs can point a person to lost tracks. The first is disagreement between two models (Fig.~\ref{fig:three}c). We flag a target when the two tracks lie more than one target width apart in more than 5\% of the frames. Opus 5.6 and Sonnet 5.6 each followed 44 targets alone, 24 on the jellyfish recordings and 20 cell lineages. Both lost target 3 on Freely swimming \clytia{}, and Sonnet alone lost seven others. We flagged all but one of these eight targets and none of the 36 that both models had kept (Supplementary Table~7). One of those flagged was lineage L20, on which Opus had followed the lower daughter instead of the upper one, so the comparison pointed to this mistake as well. A comparison of the two runs of Opus also flagged target 3, which both runs had lost. But it missed the lineage that only the second run had lost. Two cells touch there, and although the two tracks stayed within 2.2 pixels of each other, the second was closer to the neighbouring cell in nine of the lineage's 100 frames (Supplementary Note~4).

The second sign comes from the model itself. We call a view doubtful when Opus 5.6 reported the target as invisible or stated a confidence below 0.7, a limit that we chose after seeing the results. In its first runs, 181 of 1,450 views were doubtful (12\%), and in 97 of these, the target was out of sight. The other 84 were mostly on lineage L20 (34 views), on which the model followed the lower daughter, and on Freely swimming \clytia{} (35 views), the only recording on which it lost a target in these runs. Doubtful views thus mark places where a track goes astray, but they miss errors made with high confidence, such as nine of the ten wrong clicks above. A person can therefore start checking with the flagged targets and the doubtful views, although both signs can miss a single wrong click.

\section*{Discussion}

A frontier model clicked as accurately as a person on four jellyfish recordings and, in one recording of dividing cells, stayed on the followed line of descent in 99\% of the frames. Such a model can save a person's time, because every track needed at most one human starting point. However, the model itself can take longer than the person, and the time that a person needs to check its tracks is still unknown. The model also helps with data for which no reliable annotation pipeline exists. We used the same program and general instructions on all these recordings, so a laboratory would not have to build a new pipeline for each kind of data. For each recording, we still set the target width, the view sizes, the click interval and a short description of the targets, and on Homeostatic \clytia{}, the program computed optical flow at a lower resolution. Annotators will still disagree, and the model behaves like one more of them. On the jellyfish, the person's clicks were about as far from the model's clicks as from the manual reference.

The model's tracks also served as ground truth for ranking automatic trackers, and on the jellyfish, the order was much the same as with the manual reference. No single tracker was best on all four recordings, and only ground truth could show which one was best on each. A laboratory with a new kind of recording could make its own ground truth this way and check it by hand.

A person still chooses the targets and settles conventions, such as which daughter a track follows. Faint targets such as sperm tails also have to be annotated by hand, because the model missed them far more often than the person did. A person then has to check the model's tracks, above all where the model reports low confidence or an invisible target or where two models or runs disagree. Stated confidence has also helped to flag uncertain keypoints in other work\cite{kawakita2026}. In our second run on Freely swimming \clytia{}, however, it stayed high while the model followed a look-alike.

Our tests cover only a few recordings, four of one jellyfish species (24 targets), one of sperm cells (six points) and one of dividing cells (20 lineages). The 95\% intervals therefore describe these recordings rather than microscopy at large. On two further recordings of dividing cells, from the Cell Tracking Challenge\cite{maska2023}, Opus scored lower than on the open recording. We leave these results out because public use of the challenge's data needs the organizers' permission. We read this condition only after the runs and have not yet requested permission (Methods). For each target, the RIPPLE recordings hold one manual reference and the clicks of at most one person. With only one person for comparison, we cannot say where the model stands within the spread among people. A formal test of whether the model can replace human annotators needs at least three of them\cite{calderon2025}, so we could not carry it out.  On the dividing cells, the model has not yet been compared with a person's clicks or with current cell trackers.

All models came from one vendor, which may change or retire them and may have trained them on the open recording. Opus 5.6, the model under test, also ran our experiments and wrote our analysis code. While annotating, the models could open files on a computer that also held the manual references. We therefore checked afterwards, with a script, that they had opened only the images of their own sessions (Methods). We designed several tests after seeing first results, among them all tests on dividing cells (Methods), so their results must be confirmed on new recordings. Within these limits, a laboratory can let the model annotate first and a person review its tracks.

\section*{Methods}

\subsection*{Recordings and manual references}

We used the five recordings of the RIPPLE study, which describes their acquisition\cite{zimianitis2026}. They are Neural \clytia{} (400 frames of $600\times600$ pixels), Pinned \clytia{} (400 frames, $100\times100$), Homeostatic \clytia{} (48 frames, $5{,}632\times5{,}632$, one every 20~min), Freely swimming \clytia{} (400 frames, $1{,}280\times1{,}024$) and Sperm QPM, quantitative phase microscopy of human sperm cells\cite{ahmad2021} (400 frames, $1{,}224\times1{,}024$). One pixel measures 5.48~\textmu m on Neural and 0.623~\textmu m on Homeostatic \clytia{}; the RIPPLE study does not give the pixel size of the other three. The study holds two annotations of each recording. In the first, a person followed the targets with RIPPLE; we read this person's clicks and tracks from the session files of RIPPLE. In the second, the manual reference, an annotator marked each target in nearly every frame that showed it. The study describes the two as the independent work of a RIPPLE annotator and a comparison annotator but does not name them. None of the references that we used depends on optical flow. The annotators drew masks in 3D Slicer\cite{kikinis2014}, except on Homeostatic \clytia{}, where they clicked every frame in RIPPLE without using its optical flow. \unskip{} Nearly all reference positions fall on whole pixels, so differences far below one pixel carry little weight. We scored a gonad and two tentacle bulbs on Pinned \clytia{}, ten neurons on Homeostatic \clytia{}, and the mouth, a gonad and a tentacle bulb on Freely swimming \clytia{}. On each of two sperm cells, we scored the head, the middle of the tail and its tip as three separate points.

The RIPPLE study followed ten neurons on Neural \clytia{}. We used two of them (targets 1 and 2) and excluded the other eight (targets 3 to 10) from every claim about accuracy, because their stored references are almost identical to RIPPLE tracks. A script wrote these eight reference masks one day after someone had saved nearly the same tracks in RIPPLE. Each reference coincides with one of the saved tracks in 80 to 95\% of the frames and lies one pixel from it in the others (Supplementary Note~1 and Supplementary Table~1). In place of these eight neurons, we used six others from the same recording (H1 to H6), which an annotator had marked in 3D Slicer by December 2025. Our tests on this recording thus cover targets 1 and 2, which the person had annotated with RIPPLE, and H1 to H6, for which we used only the manual reference.

To test the model on dividing cells, we used an open recording of C2C12 mouse muscle precursor cells by Ker et al.\cite{ker2018} (sequence exp1\_F0009; phase contrast, $1{,}392\times1{,}040$ pixels of 1.3~\textmu m, one frame every 5~min). Of the 48 sequences in their collection, it is the only one in which people annotated every cell, for 780 frames or 65~h. They linked each daughter to its mother and marked the centre of a cell every 1 to 8 frames, and their software interpolated the positions in between. In this paper, the marked and the interpolated positions together are the reference markers. We used all 780 frames and split them into two parts. Frames 1 to 400 hold 31 to 100 annotated cells, and frames 401 to 780 hold 101 to 267. A lineage here starts from a cell in the first frame of a part and continues, at every division, with one of the two daughters. In each part, we chose ten starting cells from those that, together with their descendants, carry markers through at least 60 frames. They start lineages L1 to L10 in the first part and L11 to L20 in the second. In the first part, we took the three cells that carry a second manual annotation and drew seven others at random. In the second part, we drew all ten at random. Five of these ten cells descend from starting cells of the first part, but along other branches than the lineages of the first part (L11 from L1, L12 from L2 and L13 to L15 from L5), so the 20 lineages go back to 15 cells. We report all 20. Frames are numbered from 0 at the start of the recording, except in Supplementary Note~4, where those of the second part are numbered from the start of that part. Only the ranges 1 to 400 and 401 to 780, which name the two parts, count from 1.

\subsection*{Accuracy}

Average point precision (APP) is the percentage of frames in which a track lies within a given distance of the reference, averaged over distances of 1, 2, 4, 8 and 16 pixels. We computed it in the original pixels of each recording. For each recording, we pooled over all targets the frames that have a reference position, from the start of each track on. The benchmark that introduced these thresholds scales every video to 256 by 256 pixels\cite{doersch2022}, so its scores cannot be compared directly with ours. A frame counts as off target when the track lies farther from the reference than one target width, the approximate width of a target in the image. The target widths, which we fixed before the first run, are 4 pixels on Neural and Pinned, 40 on Homeostatic, and 12 on Freely swimming \clytia{} and Sperm QPM.

On the open recording, we report the percentage of frames on the right cell. A frame counts as right when the nearest reference marker of any cell belongs to the followed line of descent and lies within one target width of the track. Here one target width is 13 pixels. This is the median diameter of the dark cell bodies in the first frame, measured on 27 of the 31 cells as the diameter of a circle of equal area. After a division, either daughter can count, but the track has to stay on one line of descent. We therefore scored each track on the line of descent that it followed correctly in the most frames. If several lines tied, we took the one with the upper daughter at every division. The upper daughter is the one that lies higher in the first clicked frame after the division. A track passes a division when it is right in the last clicked frame before the division and in the first one after it. After seeing the results, we added a stricter score that accepts only the upper daughter, which the task text had told the model to follow.

We checked the scores with a second script, which shares only its input (the stored tracks and answers, the references and the cell lineages) with the scoring script. This second script reproduced the APP of the tracks that the model made alone, the distances between clicks and reference, and the percentages on the right cell.

\subsection*{The model as the annotator}

For each click, the model received one view, an image with five panels (Supplementary Fig.~1). Two panels showed the target, one at the first click and one at the last click. The other three were centred on the current track and showed the frame halfway between the last click and the current frame, a wide view of the current frame, and a close-up of it with a labelled coordinate grid. Supplementary Table~10 lists the panel widths, which we fixed before the first run on a recording. The task text described each recording and its targets in a few sentences and otherwise stayed the same (Supplementary Note~2). We did not tune the text or the panel widths. The model stated whether the target was visible and returned coordinates, its confidence that the click lay on the target (0 to 1) and a short reason.

As RIPPLE does\cite{zimianitis2026}, our annotation program rounded the coordinates to whole pixels after each answer and rebuilt the track through all clicks. Optical flow carries each click forward and backward from frame to frame. Between two clicks, the track blends the two carried positions, with weights that shift linearly from the earlier to the later click. When the model had reported the target as invisible, the program left the frame unclicked, and the next views followed the point that optical flow carried on from the last click. To estimate the optical flow, we scaled each recording to 8 bits by its smallest and largest value and ran dense inverse search\cite{kroeger2016} (OpenCV 5.1, medium preset) on consecutive frames. On Homeostatic \clytia{}, the program computed this flow at a quarter of the resolution along each axis while the model worked. For scoring, we rebuilt all tracks on this recording with flow at full resolution, as RIPPLE does. The tracker that uses dense inverse search flow (see below) also ran at full resolution.

\subsection*{Models and sessions}

We ran Claude Opus 5.6, Sonnet 5.6 and Haiku 5.5 (Anthropic; identifiers claude-opus-5-6, claude-sonnet-5-6 and claude-haiku-5-5) on 22 December 2026 in the client program Claude Code 2.1.355, which runs each model as an agent that acts through tools. The client sets the effort, that is, how much a model reasons before it answers. Opus ran at the highest effort (setting ``max''), and Sonnet and Haiku ran at medium effort (``medium''), so differences between the models may also reflect this setting. Opus ran in every test. Of the tests in the main text, Sonnet ran once in each except the one on Sperm QPM, and Haiku ran only in the click-for-click test on Neural, Pinned and Homeostatic \clytia{}.

In our tests, an agent worked with a command that stores its answer and names the next view, and with a tool that opens the image. One session covered all views of one to ten targets of a recording. A single agent worked through each session and kept its earlier views and answers in context. When the models worked alone on Freely swimming \clytia{}, however, three agents shared each session of 100 views, one after the other. Each new agent started from the stored clicks and saw only its own part of the views. In one session on Sperm QPM, the client once replaced the earlier part of this context by a summary.

The agents could use all tools of the client on a computer that also held the references. We instructed them to open only the images of their own session and to submit answers, and a script checked every tool call afterwards. Every call in the 158 transcripts, one per agent, obeyed these instructions. We report every session except 20 on two recordings of the Cell Tracking Challenge\cite{maska2023}, on which Opus scored lower than on the open recording. We leave these sessions out because the conditions of the challenge, which we read only after the runs, require the organizers' permission for public use outside the challenge, and we have not yet requested it.

\subsection*{Experiments}

In the click-for-click test, the model clicked at the frames of the person's RIPPLE clicks. Of the person's clicks, it received only the first on each target. We used all clicks on Neural (targets 1 and 2), Pinned and Homeostatic \clytia{}. On Freely swimming \clytia{}, the person had clicked 352 times, and we used the clicks up to the 40th per target. On Sperm QPM, the person had clicked 529 times, and we used the clicks up to the 20th per target. Both limits count the first click, and we scored each track up to the last click within its limit. The mean distances between clicks and reference leave out one click on Pinned \clytia{} and one on Sperm QPM, because the reference has no position in their frames.

In the test of the model alone, the model clicked every 20 frames on Neural, every 10 on Pinned and every 4 on Homeostatic and Freely swimming \clytia{}, and also in the last frame of each recording. For each recording, we set the interval before the first run of this test and tried only this interval. On Pinned, Homeostatic and Freely swimming \clytia{}, the tracks started from the person's first click, as did the track of target 1 on Neural \clytia{}. The tracks of the other seven neurons started, where possible, from marks that Claude Opus had placed on 13 November 2026, before this test. The log of that run names the model only as Claude Opus, without a version. The model had seen the first frame in 64 regions of $80\times80$ pixels, each next to a view of the whole frame, and had marked every neuron that it saw in a region. We merged marks within 4 pixels of each other and dropped marks within 6 pixels of the border of the image, which left 171 marks. On six of the seven neurons (target 2, H1 to H4 and H6), one of these marks lay within one target width of the reference position, and the track started from this mark. On H5, every mark lay farther away, so the track started from the reference position in the first frame.

On the open recording, the tracks started from the reference position in the first frame of each part. The model clicked every 10 frames and in the last frame in which the starting cell or any of its descendants had a marker. On L10, L16 and L19, the test therefore went on after the followed cell had left the image. The task text told the model to follow the upper daughter after a division, that is, the one that lies higher in the image.

\subsection*{Rules and reference clicks}

Two rules started from the same position as the model and clicked at the same frames. The nearest-spot rule ran a difference-of-Gaussians filter that matches the target width and clicked the extremum nearest to the current track, that is, the nearest spot of about the right size. It skipped frames without an extremum. The template rule clicked the position with the highest normalized cross-correlation to the image patch around the first click. The nearest-spot rule searched a disc and the template rule a square, each as wide as the model's close-up and centred on the rule's own track. The settings of the filter and the widths of the patch and the close-up are in Supplementary Note~6 and Supplementary Table~10. We also rebuilt each track through the reference positions at the same frames. This control, which we call the reference clicks, shows how accurate a track is when the clicks have this spacing and each of them falls on the reference.

\subsection*{Trackers and readouts}

From the RIPPLE study, we scored the stored outputs of TrackMate\cite{ershov2022}, LocoTrack\cite{cho2024} and, on Pinned \clytia{} only, SLEAP\cite{pereira2022}. SLEAP had been trained on 39 labelled frames of that recording, with four more for validation, and its output repeats most of these labels. We also ran eight classical trackers (settings in Supplementary Note~6). Seven of them, which use OpenCV 5.1, are dense inverse search flow (called \emph{optical flow only} in Table~\ref{tab:one} and \emph{flow only} in Supplementary Table~4), Farneb\"ack flow, pyramidal Lucas--Kanade, template matching to the first or to the previous frame, phase correlation and multiple-instance learning. The eighth, the nearest-spot tracker, uses the filter of the nearest-spot rule. A frame that lacked a tracker position counted as a miss. On Neural \clytia{}, we compared the trackers on targets 1 and 2 and H1 to H5, the seven neurons that two stored runs of LocoTrack cover. We ranked the trackers by APP against the manual reference and against the tracks of the model and compared the two rankings by Kendall's $\tau_b$.

Bell size is the sum of the three distances between the organs on Pinned \clytia{}. A calcium trace shows $\Delta F/F_0$ over time. Here $F$ is the brightness at the tracked pixel or, for the correlations in the main text, its mean over a disc one target width across (Supplementary Note~3). In both cases, $F_0$ is the mean of $F$ over the first 11 frames\cite{zimianitis2026}. 

To separate the choice of the target from the choice of a point within it, we also centred the tracks (Supplementary Table~9). For this centring, we moved each point of the tracks and of the reference to the nearest extremum of the difference-of-Gaussians filter within half a target width. A point that lacked such an extremum stayed in place. Such an extremum existed for all reference positions on Homeostatic, 98\% on Neural, 95\% on Pinned and 57\% on Freely swimming \clytia{}.

\subsection*{Lost tracks and flags}

We call a track lost when it is off target or, on the open recording, off the right cell in more than 5\% of the frames with a reference position, and kept otherwise. In both runs on the jellyfish recordings, every track that Opus kept was on target in the last frame with a reference position. Two of these tracks came close to the limit of 5\%. Neural target 1 was off target in 18 and 19 of 400 frames in the two runs, and Homeostatic target 3 in 2 of 48. On these two targets, the reference clicks were off target in 17 and 2 frames.

The number of kept targets depends on the limit of one target width. With half a target width, each run of Opus would keep 15 of the 24 targets, and the reference clicks 16. On the 18 targets that the person had also followed, Opus would keep 11 and the reference clicks 12, whereas the person's RIPPLE tracks, which use more clicks, would keep 16. We also checked whether a track had moved to another target. On Neural, Pinned and Homeostatic \clytia{}, the tracks of Opus were always nearer to their own target than to any other target that we scored. On Freely swimming \clytia{}, they were nearer to another target in 24 of 1,008 frames in each run.

From the tracks alone, we flag a target when the tracks of two models, or of two runs of one model, lie more than one target width apart in more than 5\% of all frames. We compared Opus 5.6 with Sonnet 5.6 and the two runs of Opus 5.6 with each other. In both comparisons, we had planned to count only the targets that the first run of Opus 5.6 had lost. Because Sonnet lost targets that Opus kept, we also counted the targets that either one had lost (Supplementary Table~7 and Fig.~\ref{fig:three}c). As a second sign of error, we counted the clicks with a stated confidence below 0.7 and the views in which the model reported the target as invisible. We chose 0.7 after seeing the results. With a limit of 0.6, the lost jellyfish target and lineage L20 would still have shown this sign.

\subsection*{Statistics and analysis plan}

Each recording covers one animal or one field of cells, and the clicks on one target are repeated measurements of it. We therefore resampled whole targets and give 95\% percentile intervals from 10,000 bootstrap resamples (random seed 20261222, which we also used for the random choice of the cell lineages). With 2 to 10 targets per recording, these intervals are rough, so we did not test for significance. Supplementary Note~4 also gives intervals for the open recording from resamples of families, that is, of all lineages that go back to one cell.

We wrote the analysis plan on 22 December 2026, before computing any result of the new runs. We knew the recordings from earlier work and had already seen how far the person's clicks lay from the manual reference. The plan fixed the click-for-click test on five recordings, the test of the model alone on Neural, Pinned and Homeostatic \clytia{}, the ranking of trackers, the readouts, the centring and the flags. It also covered a test in which the model chooses among marked positions instead of clicking (Supplementary Note~5). We added the two rules before scoring any run.

We added all other tests after seeing first results and treat them as exploratory (Supplementary Note~5 lists them in order). On the jellyfish recordings, these are the second runs of Opus and the test of Opus alone on Freely swimming \clytia{}, where it had clicked as accurately as the person. They also include the runs of Sonnet 5.6 alone on all four of these recordings and click for click on Freely swimming \clytia{}. All runs on the open recording are exploratory too, as are the 20 sessions on the Cell Tracking Challenge, which we leave out. On the open recording, we fixed the lineages, the click interval, all sizes, the task text and the scoring of the first part before any model saw a view. After the results of this part, we planned the second part and the second run on the first part. Both used the same settings, and we entered them in the plan before the first view of each.

Across recordings, the added analyses cover the reference clicks, the distances between model and person, and the distances between track and reference before a click. We also counted the targets that either model lost, the views with low confidence, the wrong clicks by their confidence, and the targets kept under stricter limits. On single recordings, we added the flow at full resolution (Homeostatic \clytia{}), the split of the sperm targets into heads and tails, and the shifted manual tracks and averaged calcium traces (Neural \clytia{}). For the cell lineages, we added the stricter score and the intervals for families.

\bmhead{Ethics}
We used existing recordings only. The sperm cells came from participants who had given informed consent to the study that recorded the cells\cite{ahmad2021}. That study had been approved by the Regional Committee for Medical and Health Research Ethics of Norway (REK nord). \textit{Clytia hemisphaerica} is an invertebrate and falls outside the regulations on animal research. \unskip{}

\bmhead{Use of artificial intelligence}
In the tests above, Claude models clicked in an annotator's place. Under our direction, Claude Opus 5.6 in Claude Code also carried out the experiments, wrote the analysis code and assisted in drafting this manuscript. The scripts build on an unpublished package of ours, whose commit history names Claude Fable 5.2 and Cursor as co-authors. \unskip{}

\backmatter

\bmhead{Data availability}
The raw recordings of the RIPPLE study are currently private because of ongoing project considerations; its corresponding authors may share them upon request\cite{zimianitis2026}. The person's clicks and tracks and the coordinates of the manual references for all five recordings are in the archived RIPPLE repository\cite{rippledata}. The open recording of C2C12 cells and its manual annotation are available from the Open Science Framework (\url{https://osf.io/ysaq2/}, sequence exp1\_F0009, licence CC BY 4.0)\cite{ker2018}. The Supplementary Data and Software of this paper hold the manual references of neurons H1 to H6; the coordinates of all views; and the answers, tracks, task text, analysis plan and scores of this study. Source data are provided with this paper. \unskip{}

\bmhead{Code availability}
RIPPLE is available at \url{https://github.com/Le0nZim/ripple}, with an archived copy\cite{rippledata}. The Supplementary Data and Software also contain the code of this study, which consists of a stand-alone annotation tool with a demo, a script that recomputes the main numbers from the tables, and the analysis scripts. The analysis scripts call an unpublished software package of ours, which reads the recordings, estimates optical flow, finds spots and draws the views. \unskip{}

\setlength{\bibsep}{1pt}

\bmhead{Acknowledgements}
We thank J. O. Kimura, K. Cunningham and B. Weissbourd for the recordings of \clytia{}; A. Ahmad, M. Nystad and B. S. Ahluwalia for the sperm recording; and K. Buckhalter, P. Thenahandi, J. O. Kimura and X. Liang for annotations\cite{zimianitis2026}. The open recording comes from D. F. E. Ker and colleagues\cite{ker2018}. \unskip{}

\bmhead{Author contributions}
D.N.W. proposed this study, set its scope and wrote the software package on which its scripts build. L.Z. developed RIPPLE, annotated data and directed the new experiments, which Claude Opus 5.6 carried out (Methods). \unskip{}

\bmhead{Competing interests}
The authors declare no competing interests. \unskip{}


\begin{thebibliography}{10}
\expandafter\ifx\csname url\endcsname\relax
  \def\url#1{\burl{#1}}\fi
\expandafter\ifx\csname urlprefix\endcsname\relax\def\urlprefix{URL }\fi
\providecommand{\bibinfo}[2]{#2}
\providecommand{\eprint}[2][]{\url{#2}}
\providecommand{\doi}[1]{\url{https://doi.org/#1}}
\bibcommenthead

\bibitem{chenouard2014}
\bibinfo{author}{Chenouard, N.} \emph{et~al.}
\newblock \bibinfo{title}{{Objective comparison of particle tracking methods}}.
\newblock \emph{\bibinfo{journal}{Nat. Methods}} \textbf{\bibinfo{volume}{11}},
  \bibinfo{pages}{281--289} (\bibinfo{year}{2014}).

\bibitem{maska2023}
\bibinfo{author}{Ma{\v{s}}ka, M.} \emph{et~al.}
\newblock \bibinfo{title}{{The Cell Tracking Challenge: 10 years of objective
  benchmarking}}.
\newblock \emph{\bibinfo{journal}{Nat. Methods}} \textbf{\bibinfo{volume}{20}},
  \bibinfo{pages}{1010--1020} (\bibinfo{year}{2023}).

\bibitem{ker2018}
\bibinfo{author}{Ker, D. F.~E.} \emph{et~al.}
\newblock \bibinfo{title}{{Phase contrast time-lapse microscopy datasets with
  automated and manual cell tracking annotations}}.
\newblock \emph{\bibinfo{journal}{Sci. Data}} \textbf{\bibinfo{volume}{5}},
  \bibinfo{pages}{180237} (\bibinfo{year}{2018}).

\bibitem{zimianitis2026}
\bibinfo{author}{Zimianitis, L.} \emph{et~al.}
\newblock \bibinfo{title}{{Motion-guided sparse correction enables
  expert-quality point tracking across diverse microscopy regimes}}.
\newblock \bibinfo{howpublished}{Preprint at
  \url{https://arxiv.org/abs/2605.29220}} (\bibinfo{year}{2026}).

\bibitem{fukai2023}
\bibinfo{author}{Fukai, Y.~T.} \& \bibinfo{author}{Kawaguchi, K.}
\newblock \bibinfo{title}{{LapTrack: linear assignment particle tracking with
  tunable metrics}}.
\newblock \emph{\bibinfo{journal}{Bioinformatics}}
  \textbf{\bibinfo{volume}{39}}, \bibinfo{pages}{btac799}
  (\bibinfo{year}{2023}).

\bibitem{padovani2022}
\bibinfo{author}{Padovani, F.}, \bibinfo{author}{Mairh{\"o}rmann, B.},
  \bibinfo{author}{Falter-Braun, P.}, \bibinfo{author}{Lengefeld, J.} \&
  \bibinfo{author}{Schmoller, K.~M.}
\newblock \bibinfo{title}{{Segmentation, tracking and cell cycle analysis of
  live-cell imaging data with Cell-ACDC}}.
\newblock \emph{\bibinfo{journal}{BMC Biol.}} \textbf{\bibinfo{volume}{20}},
  \bibinfo{pages}{174} (\bibinfo{year}{2022}).

\bibitem{kroeger2016}
\bibinfo{author}{Kroeger, T.}, \bibinfo{author}{Timofte, R.},
  \bibinfo{author}{Dai, D.} \& \bibinfo{author}{Van~Gool, L.}
  \bibinfo{title}{{Fast optical flow using dense inverse search}}.
\newblock In \emph{\bibinfo{booktitle}{Computer Vision -- ECCV 2016}},
  \bibinfo{pages}{471--488} (\bibinfo{publisher}{Springer},
  \bibinfo{year}{2016}).

\bibitem{gilardi2023}
\bibinfo{author}{Gilardi, F.}, \bibinfo{author}{Alizadeh, M.} \&
  \bibinfo{author}{Kubli, M.}
\newblock \bibinfo{title}{{ChatGPT outperforms crowd workers for
  text-annotation tasks}}.
\newblock \emph{\bibinfo{journal}{Proc. Natl Acad. Sci. USA}}
  \textbf{\bibinfo{volume}{120}}, \bibinfo{pages}{e2305016120}
  (\bibinfo{year}{2023}).

\bibitem{brown2025}
\bibinfo{author}{Brown, J.}, \bibinfo{author}{Kirjner, A.},
  \bibinfo{author}{Vivekananthan, A.} \& \bibinfo{author}{Boyden, E.}
  \bibinfo{title}{{ConnectomeBench: can LLMs proofread the connectome?}}
\newblock In \emph{\bibinfo{booktitle}{Advances in Neural Information
  Processing Systems, Datasets and Benchmarks Track}} (\bibinfo{year}{2025}).

\bibitem{bundele2026}
\bibinfo{author}{Bundele, V.}, \bibinfo{author}{Agrawal, S.},
  \bibinfo{author}{Hosseinzadeh, M.}, \bibinfo{author}{Nguyen, T.~N.} \&
  \bibinfo{author}{Lensch, H. P.~A.} \bibinfo{title}{{When trackers fail:
  VLM-guided verification and recovery for robust video object segmentation}}.
\newblock In \emph{\bibinfo{booktitle}{Advances in Neural Information
  Processing Systems}} (\bibinfo{year}{2026}).

\bibitem{kawakita2026}
\bibinfo{author}{Kawakita, G.}
\newblock \bibinfo{title}{{Vision-language models as zero-shot annotators for
  animal pose estimation}}.
\newblock \bibinfo{howpublished}{Preprint at
  \url{https://arxiv.org/abs/2612.13460}} (\bibinfo{year}{2026}).

\bibitem{shaevitz2026}
\bibinfo{author}{Shaevitz, J.~W.}, \bibinfo{author}{Sierra, M.~G.},
  \bibinfo{author}{Kim, S.~K.} \& \bibinfo{author}{Pletcher, S.~D.}
\newblock \bibinfo{title}{{Learning fly pose from vision-language
  annotations}}.
\newblock \bibinfo{howpublished}{Preprint at
  \url{https://doi.org/10.64898/2026.09.30.755712}} (\bibinfo{year}{2026}).

\bibitem{fu2024}
\bibinfo{author}{Fu, X.} \emph{et~al.} \bibinfo{title}{{BLINK: multimodal large
  language models can see but not perceive}}.
\newblock In \emph{\bibinfo{booktitle}{Computer Vision -- ECCV 2024}},
  \bibinfo{pages}{148--166} (\bibinfo{publisher}{Springer},
  \bibinfo{year}{2024}).

\bibitem{theodoro2026}
\bibinfo{author}{Theodoro, I.}, \bibinfo{author}{Bragantini, J.} \&
  \bibinfo{author}{Royer, L.~A.}
\newblock \bibinfo{title}{{CellTrack-Bench: microscopic cell tracking benchmark
  for vision-language models}}.
\newblock \bibinfo{howpublished}{Preprint at
  \url{https://arxiv.org/abs/2610.31566}} (\bibinfo{year}{2026}).

\bibitem{weissbourd2021}
\bibinfo{author}{Weissbourd, B.} \emph{et~al.}
\newblock \bibinfo{title}{{A genetically tractable jellyfish model for systems
  and evolutionary neuroscience}}.
\newblock \emph{\bibinfo{journal}{Cell}} \textbf{\bibinfo{volume}{184}},
  \bibinfo{pages}{5854--5868} (\bibinfo{year}{2021}).

\bibitem{doersch2022}
\bibinfo{author}{Doersch, C.} \emph{et~al.} \bibinfo{title}{{TAP-Vid: a
  benchmark for tracking any point in a video}}.
\newblock In \emph{\bibinfo{booktitle}{Advances in Neural Information
  Processing Systems 35, Datasets and Benchmarks Track}},
  \bibinfo{pages}{13610--13626} (\bibinfo{year}{2022}).

\bibitem{cho2024}
\bibinfo{author}{Cho, S.} \emph{et~al.} \bibinfo{title}{{Local all-pair
  correspondence for point tracking}}.
\newblock In \emph{\bibinfo{booktitle}{Computer Vision -- ECCV 2024}},
  \bibinfo{pages}{306--325} (\bibinfo{publisher}{Springer},
  \bibinfo{year}{2024}).

\bibitem{calderon2025}
\bibinfo{author}{Calderon, N.}, \bibinfo{author}{Reichart, R.} \&
  \bibinfo{author}{Dror, R.} \bibinfo{title}{{The alternative annotator test
  for LLM-as-a-judge: how to statistically justify replacing human annotators
  with LLMs}}.
\newblock In \emph{\bibinfo{booktitle}{Proceedings of the 63rd Annual Meeting
  of the Association for Computational Linguistics}},
  \bibinfo{pages}{16051--16081} (\bibinfo{year}{2025}).

\bibitem{ahmad2021}
\bibinfo{author}{Ahmad, A.} \emph{et~al.}
\newblock \bibinfo{title}{{High-throughput spatial sensitive quantitative phase
  microscopy using low spatial and high temporal coherent illumination}}.
\newblock \emph{\bibinfo{journal}{Sci. Rep.}} \textbf{\bibinfo{volume}{11}},
  \bibinfo{pages}{15850} (\bibinfo{year}{2021}).

\bibitem{kikinis2014}
\bibinfo{author}{Kikinis, R.}, \bibinfo{author}{Pieper, S.~D.} \&
  \bibinfo{author}{Vosburgh, K.~G.} \bibinfo{title}{{3D Slicer: a platform for
  subject-specific image analysis, visualization, and clinical support}}.
\newblock In \emph{\bibinfo{booktitle}{Intraoperative Imaging and Image-Guided
  Therapy}}, \bibinfo{pages}{277--289} (\bibinfo{publisher}{Springer},
  \bibinfo{year}{2014}).

\bibitem{ershov2022}
\bibinfo{author}{Ershov, D.} \emph{et~al.}
\newblock \bibinfo{title}{{TrackMate 7: integrating state-of-the-art
  segmentation algorithms into tracking pipelines}}.
\newblock \emph{\bibinfo{journal}{Nat. Methods}} \textbf{\bibinfo{volume}{19}},
  \bibinfo{pages}{829--832} (\bibinfo{year}{2022}).

\bibitem{pereira2022}
\bibinfo{author}{Pereira, T.~D.} \emph{et~al.}
\newblock \bibinfo{title}{{SLEAP: a deep learning system for multi-animal pose
  tracking}}.
\newblock \emph{\bibinfo{journal}{Nat. Methods}} \textbf{\bibinfo{volume}{19}},
  \bibinfo{pages}{486--495} (\bibinfo{year}{2022}).

\bibitem{rippledata}
\bibinfo{author}{Zimianitis, L.} \emph{et~al.}
\newblock \bibinfo{title}{{RIPPLE: video annotation and motion-guided
  sparse-correction point tracking for biological microscopy, version 1.4.1}}.
\newblock \bibinfo{howpublished}{Zenodo
  \url{https://doi.org/10.5281/zenodo.24950006}} (\bibinfo{year}{2026}).

\end{thebibliography}
\end{document}


{\Large\bfseries Testing frontier AI models as a replacement for human annotators of microscopy video\par}\medskip
{\large Supplementary Information\par}\medskip
Leonidas Zimianitis and Dushan N. Wadduwage

\note{1}{Origin of the Neural reference tracks}

The RIPPLE study scored ten neurons of Neural \clytia{} against stored reference tracks\cite{zimianitis2026}. Before we reused these tracks, we checked whether they are independent of RIPPLE. For this check, we compared them with the tracks that the study had exported from RIPPLE (the RIPPLE exports) and with the masks that annotators had drawn in 3D Slicer (Supplementary Table~1). The references of targets 1 and 2 match masks from 3D Slicer, but we conclude below that those of targets 3 to 10 derive from RIPPLE tracks.

\textit{Targets 3 to 10.} For each of these eight neurons, one RIPPLE export of 12 February 2026 (00:44 GMT) contains a track that is almost identical to the reference. Reference and exported track differ in exactly 80 of the 400 frames for target 3 and in exactly 20 frames for each of the others, and every difference measures one pixel. A script wrote all eight reference masks within 13~s, 23~h after this export, and their files carry the header of the Python package pynrrd instead of that of 3D Slicer. None of the masks from 3D Slicer that we found on this recording belongs to one of these eight neurons. Three of the exported tracks contain 7 to 16 clicks and are the person's RIPPLE tracks of targets 3 to 5 as they stood on that day. The other five contain a single click each. RIPPLE filled in their remaining frames, and the export logs 4 to 8~s of work on each.

\textit{Origin of the exported tracks.} For targets 3 to 5, the person's clicks and optical flow alone reproduce the person's RIPPLE tracks exactly, to the whole pixel, in 98.2, 78.5 and 89.5\% of the frames. For targets 6 to 10, the exported positions lie exactly on a maximum of an automatic spot filter (difference of Gaussians, radius 3.5 pixels) in 98 to 100\% of the frames. The same holds for the other 17 one-click tracks of the export, which we had used to choose the radius of the filter. Positions that an annotator placed in 3D Slicer on this recording (targets 1 and 2, H1 to H6) lie on a maximum in only 45 to 73\% of the frames. The stored reference of targets 6 to 10 lies on a maximum in 93.5 to 94.5\% of the frames. In all 100 frames in which it differs from the export (20 for each of these five targets), it misses the maximum.

\textit{Targets 1 and 2.} The reference equals the person's RIPPLE track in only 48 and 35\% of the frames, with differences of up to 5.7 and 2.8 pixels. An annotator drew masks of both targets in 3D Slicer, and these masks match the reference in 100 and 98\% of the frames. A Python script also wrote the reference files of these two targets, on 13 February 2026, so their independence rests on the masks from 3D Slicer.

One of us (L.Z.) reports that targets 3 to 10 were annotated by hand. For these neurons, however, the study's folder of manual annotations contains only the masks that the script wrote, and these nearly repeat the exported tracks. The labels that the study gave to the tracker SLEAP are no separate annotation either, because they repeat the person's RIPPLE clicks. For these eight neurons, all 83 labels are in frames in which the person had clicked, half of them within 0.22 pixels of the click. We therefore conclude that the stored references of these eight neurons derive from RIPPLE tracks, so agreement with them does not measure how accurately a person or a model annotates with RIPPLE. The files do not show why the stored references repeat the exported tracks. \unskip{}

In place of these eight neurons, we used six others from the same recording (H1 to H6). An annotator had drawn their masks in 3D Slicer by 19 December 2025, before the export of 12 February 2026 and a later one of 18 April 2026. Their positions equal the closest exported RIPPLE track in 68 and 72\% of the frames for H1 and H2. For H4 and H5, which appear only in the export of 18 April 2026 and therefore have dashes in Supplementary Table~1, the positions agree in 62 and 56\%. Every exported track lies more than 20 pixels, on average, from H3 and H6.

With this choice of targets, the average point precision (APP) of the person's RIPPLE tracks falls from 98.0 on all ten stored references to 95.4 on targets 1 and 2. We scored the final tracks of the session files, as the RIPPLE study did. One spreadsheet of that study holds earlier states of some tracks; for target 1, the earlier state has 34 clicks instead of 42. The tracks in the spreadsheet reach 97.7 on all ten references and 94.7 on targets 1 and 2.

\textit{Other recordings.} We found no sign that the reference of any other recording shares its origin with the person's RIPPLE tracks. The reference masks of Pinned \clytia{}, Freely swimming \clytia{} and Sperm QPM carry the header that 3D Slicer writes. The reference of Homeostatic \clytia{} is itself a RIPPLE file, but the annotators had clicked every frame in it (Methods). It contains 48 positions per neuron, has no correction clicks and marks the optical flow as unused. The person's RIPPLE tracks equal the reference in 40 to 42\% of the frames on Pinned, 0 to 10\% on Homeostatic, 8 to 15\% on Freely swimming \clytia{} and 0 to 3\% on Sperm QPM.

\begin{table}[htbp]
\caption{\textbf{Agreement of each Neural reference track with other tracks of the same neuron.} Same, percentage of the 400 frames in which both positions are identical. Upper part, the eight neurons that we excluded. Lower part, the eight neurons that we used. Dashes mark neurons that are missing from the person's final session (third column) or that are more than 3 pixels, on average, from every track of the export (next three columns). Dates for H1 to H6 are file dates. The person later added eight clicks to target 1, one to target 5, and 6 to 12 to each of targets 6 to 10.}
\resizebox{\textwidth}{!}{\begin{tabular}{@{}lcccccc@{}}
\toprule
 & Reference mask file & Same as person's & \multicolumn{3}{c}{Closest track in the RIPPLE export of 12 Feb. 2026, 00:44} & Same as a mask \\
\cmidrule(lr){4-6}
Neuron & written (GMT) & RIPPLE track (\%) & same (\%) & frames that differ & clicks on it & drawn in 3D Slicer (\%) \\
\midrule
Target 3 & 12 Feb. 2026, 23:43:45 & 80 & 80 & 80 & 7 & other neurons only \\
Target 4 & 12 Feb. 2026, 23:43:47 & 95 & 95 & 20 & 10 & other neurons only \\
Target 5 & 12 Feb. 2026, 23:43:49 & 92 & 95 & 20 & 16 & other neurons only \\
Target 6 & 12 Feb. 2026, 23:43:50 & 49 & 95 & 20 & 1 & other neurons only \\
Target 7 & 12 Feb. 2026, 23:43:52 & 56 & 95 & 20 & 1 & other neurons only \\
Target 8 & 12 Feb. 2026, 23:43:54 & 55 & 95 & 20 & 1 & other neurons only \\
Target 9 & 12 Feb. 2026, 23:43:56 & 60 & 95 & 20 & 1 & other neurons only \\
Target 10 & 12 Feb. 2026, 23:43:58 & 43 & 95 & 20 & 1 & other neurons only \\
\midrule
Target 1 & 13 Feb. 2026, 00:29:08 & 48 & 45 & 219 & 34 & 100 \\
Target 2 & 13 Feb. 2026, 01:12:57 & 35 & 35 & 260 & 33 & 98 \\
H1 & 19 Dec. 2025 & -- & 68 & 130 & 1 & 100 \\
H2 & 19 Dec. 2025 & -- & 72 & 110 & 1 & 100 \\
H3 & 19 Dec. 2025 & -- & -- & -- & -- & 100 \\
H4 & 19 Dec. 2025 & -- & -- & -- & -- & 100 \\
H5 & 19 Dec. 2025 & -- & -- & -- & -- & 100 \\
H6 & 19 Dec. 2025 & -- & -- & -- & -- & 100 \\
\bottomrule
\end{tabular}
}
\end{table}

\note{2}{What the model saw and read}

Supplementary Fig.~1 shows one view as the model received it. We blurred every panel lightly (Gaussian filter, standard deviation 0.7 pixels). We then stretched its contrast from the 1st percentile of the panel to the 99.5th percentile within a disc around its centre. The disc has a radius of two target widths; in the wide view, its radius is half the width of panels 1 to 3.

Each session opened with instructions for two commands, one that prints the queries (one query per view) and one that stores the answers. The same message set the rules:

\begin{quote}\footnotesize
\begin{itemize}\setlength{\itemsep}{0pt}
\item Decide from the images you are shown, by eye. Do not open any other file or folder (no directory listings, no state or session files, no recordings, spreadsheets or code), do not write or run code to analyse images, and do not start other agents. The transcript is checked afterwards, and a run that breaks this rule is thrown away.
\item Give every query the same care. Read the coordinates off the grid labels each time.
\item Keep apostrophes out of the ``reason'' text so the shell quoting stays intact.
\item If the command reports an error, correct your answer and send it again. If the error persists, stop and report the message.
\end{itemize}
\end{quote}

The command that prints the queries then gave this task text:

\begin{quote}\footnotesize
You are the annotator in a point-tracking experiment on a microscopy recording. For each target you are told where it is in one frame. You then click it in later frames, one frame at a time. Between your clicks a program carries the point along with the motion of the image, so each click corrects the drift since the last one and becomes the starting point for what follows.

The recording: \textit{[description of the recording, see below]}

Each query is one image with five panels.
\begin{enumerate}\setlength{\itemsep}{0pt}
\item The target in the first frame, at the centre of the ring.
\item Your last click, at the centre of the ring.
\item The frame halfway between your last click and the query frame, centred on the program's position. No mark.
\item Query frame, wide view. The box is the region of panel 5.
\item Query frame, close-up with a grid. The grid gives image coordinates in pixels; x is labelled along the top and increases to the right, y is labelled at the left and increases downwards. A grid line runs through the centre of its pixel. The panel is centred on the program's position, which may have drifted off the target.
\end{enumerate}
Contrast is stretched separately in every panel, so compare shapes, sizes and neighbours, not brightness.

Answer with image coordinates read off the grid of panel 5 as carefully as you can, decimals allowed. If the target lies outside panel 5, estimate its position from panel 4, whose edges are labelled in the same coordinates. If you cannot tell where the target is, or it is hidden, answer ``visible'': false: no click is placed and nobody else looks at the frame. A click on the wrong object is worse than no click. ``confidence'' is the probability, 0 to 1, that your click is on the target.

\end{quote}

The model had to answer in this format:

\begin{quote}\footnotesize\ttfamily\raggedright
\{\textquotedbl{}ID\textquotedbl{}: \{\textquotedbl{}x\textquotedbl{}: 123.4, \textquotedbl{}y\textquotedbl{}: 56.7, \textquotedbl{}visible\textquotedbl{}: true, \textquotedbl{}confidence\textquotedbl{}: 0.9, \textquotedbl{}reason\textquotedbl{}: \textquotedbl{}a few words\textquotedbl{}\}, ...\}
\end{quote}

The descriptions of the recordings read:

\begin{itemize}\setlength{\itemsep}{0pt}\footnotesize
\item \textbf{Neural.} Calcium imaging of a small jellyfish seen from above, 600 x 600 pixels, 400 frames. The animal contracts during the recording. The targets are neurons: small bright dots about 4 pixels wide, whose brightness rises and falls as they fire. Click the centre of the dot.
\item \textbf{Pinned.} A pinned jellyfish seen from above, brightfield, 100 x 100 pixels, 400 frames. The bell pulses. The targets are small dark spots about 4 pixels wide at the rim of the bell. Click the centre of the spot.
\item \textbf{Homeostatic.} Fluorescence recording of a whole jellyfish seen from above, 5632 x 5632 pixels, 48 frames taken 20 minutes apart. The targets are small bright cell bodies about 40 pixels wide, and other cells of the same kind lie nearby. Click the centre of the cell body.
\item \textbf{Freely swimming.} A small jellyfish swimming freely in a round dish, brightfield, 1280 x 1024 pixels, 400 frames. The animal turns and moves several pixels per frame. The targets are dark spots on the animal about 12 pixels wide. Click the centre of the spot.
\item \textbf{Sperm QPM.} Swimming sperm cells, quantitative phase microscopy, 1224 x 1024 pixels, 400 frames. The targets are points on sperm cells: heads, and points along tails that have no distinct spot. Click the same point of the same cell.
\item \textbf{C2C12 cells.} Phase-contrast recording of a dish of cultured muscle precursor cells, 1392 x 1040 pixels, 400 (second part: 380) frames taken 5 minutes apart. The targets are cells: dark bodies about 13 pixels wide with a bright halo, and other cells of the same kind lie nearby. Cells move, change shape, round up and divide. Click the centre of the cell body. If it divides, follow the daughter that lies higher in the image.
\end{itemize}

The text places all targets of Pinned \clytia{} at the rim of the bell, but target 2, a gonad, lies just inside the rim.

Each query named the target, the frame, its place in the series (for instance ``3 of 20'') and the image file. An image measured 1,220 by 1,100 pixels. The client, Claude Code, added its own system prompt, the descriptions of its tools and the standing notes that its user had stored on the computer that ran the sessions. These notes concerned a computing cluster, the version of OpenCV, the origin of the Neural reference tracks and, in the sessions on the open recording, the status of this manuscript. None of these notes gave a position or a score.

\begin{figure}[htbp]
\centering\includegraphics[width=0.80\textwidth]{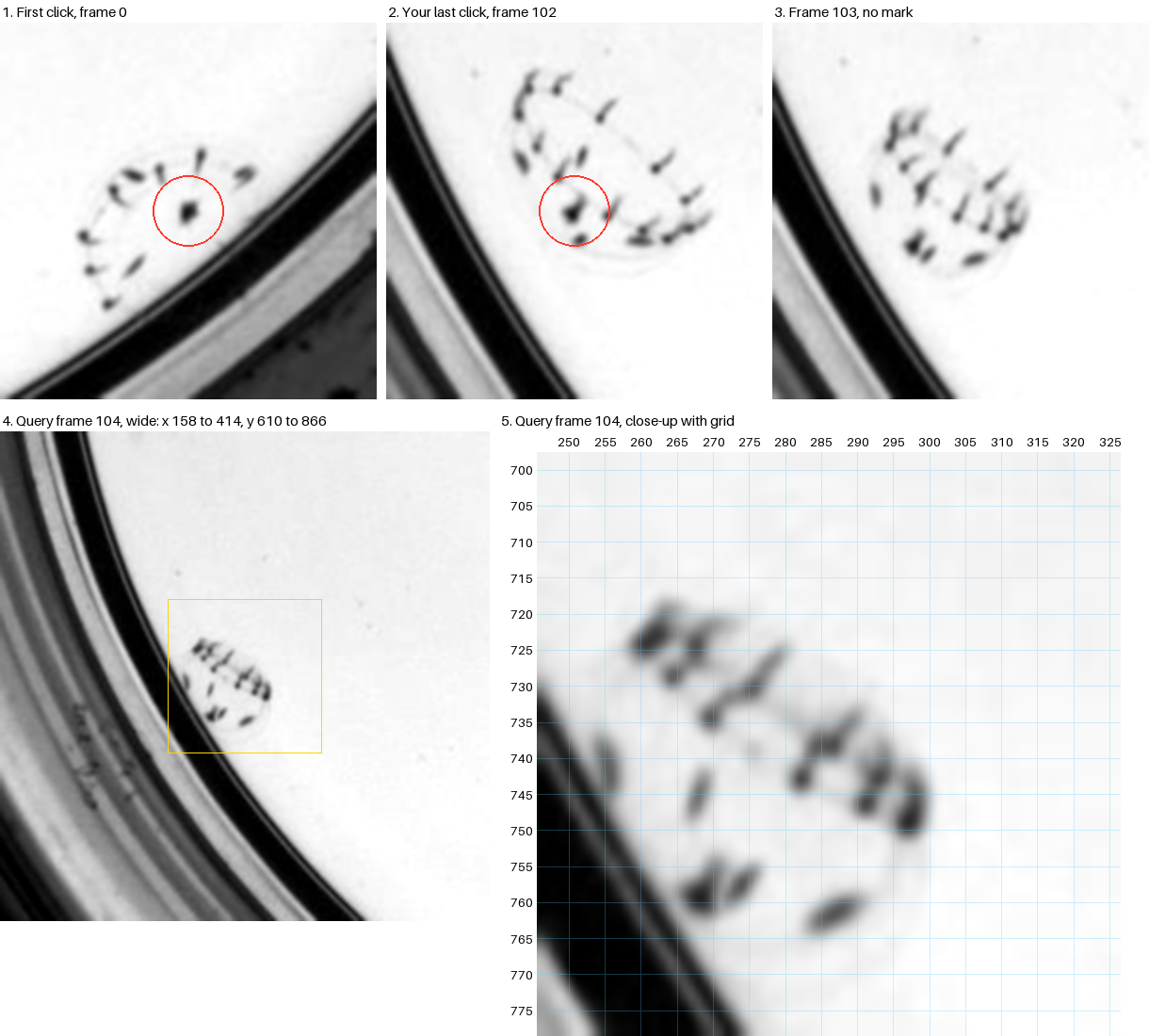}
\caption{\textbf{One view as the model received it.} This is the view of Fig.~1b (Freely swimming \clytia{}, target 1, frame 104). The red rings mark the first click and the model's last click. Panels 3 to 5 are centred on the track as it stood before the model clicked in this frame. The yellow box in panel 4 marks the region of panel 5. The labels call the current frame the query frame.}
\end{figure}

\clearpage
\section*{Supplementary Tables 2 to 5}

\begin{table}[htbp]
\caption{\textbf{Click for click, per target.} Mean distances between the clicks of Claude Opus 5.6 (model), the clicks of the person with RIPPLE and the manual reference (ref.), over the frames in which the model placed a click and the reference has a position. Clicks, number of clicks that we compared. Dashes mark the neuron that the person had clicked only once, at the start of its track. Ref. clicks, tracks through the reference positions at the same frames. On Freely swimming \clytia{}, we compared the clicks after the start up to the 40th per target, and on Sperm QPM those up to the 20th. We scored each track up to the last click within its limit. Targets 1 and 4 of Sperm QPM are the heads, on which the person had clicked only 8 and 16 times. Homeostatic target 4 appears twice in frame 4, once on each side of a seam between two image tiles. The person clicked one copy, and the reference and the model marked the other, 42 pixels away.}
\small\centering\begin{tabular}{@{}llccccccc@{}}
\toprule
 & & & \multicolumn{3}{c}{Mean distance (pixels)} & \multicolumn{3}{c}{APP (\%)} \\
\cmidrule(lr){4-6}\cmidrule(l){7-9}
Recording & Target & Clicks & model--ref. & person--ref. & model--person & model & person & ref. clicks \\
\midrule
Neural & Target 1 & 41 & 0.49 & 0.57 & 0.46 & 95.6 & 95.5 & 95.5 \\
 & Target 2 & 32 & 0.23 & 0.22 & 0.16 & 91.5 & 91.4 & 92.3 \\
 & \textit{all} & 73 & 0.37 & 0.42 & 0.33 & 93.5 & 93.5 & 93.9 \\
\midrule
Pinned & Target 1 & 44 & 0.30 & 0.37 & 0.36 & 97.5 & 97.2 & 96.4 \\
 & Target 2 & 25 & 0.24 & 0.34 & 0.28 & 95.5 & 95.5 & 95.5 \\
 & Target 3 & 43 & 0.42 & 0.48 & 0.33 & 96.0 & 97.0 & 96.6 \\
 & \textit{all} & 112 & 0.34 & 0.41 & 0.33 & 96.3 & 96.5 & 96.2 \\
\midrule
Homeostatic & Target 1 & 3 & 2.28 & 3.11 & 1.80 & 68.8 & 68.8 & 73.3 \\
 & Target 2 & 6 & 1.63 & 1.89 & 2.20 & 65.0 & 65.4 & 69.2 \\
 & Target 3 & 4 & 1.31 & 1.41 & 1.83 & 68.3 & 71.2 & 70.8 \\
 & Target 4 & 8 & 2.65 & 9.85 & 9.68 & 50.8 & 50.0 & 59.2 \\
 & Target 5 & 4 & 1.47 & 2.02 & 2.15 & 59.2 & 59.2 & 59.6 \\
 & Target 6 & 4 & 1.31 & 2.58 & 1.96 & 59.6 & 63.7 & 65.4 \\
 & Target 7 & 1 & 1.41 & 2.00 & 1.41 & 61.7 & 55.4 & 68.3 \\
 & Target 8 & 0 & -- & -- & -- & 75.4 & 75.4 & 75.4 \\
 & Target 9 & 1 & 0.00 & 0.00 & 0.00 & 56.2 & 56.2 & 56.2 \\
 & Target 10 & 6 & 3.84 & 2.21 & 2.74 & 59.6 & 66.7 & 66.2 \\
 & \textit{all} & 37 & 2.12 & 3.75 & 3.72 & 62.5 & 63.2 & 66.4 \\
\midrule
Freely swimming & Target 1 & 39 & 1.15 & 1.18 & 1.57 & 77.2 & 74.8 & 82.7 \\
 & Target 2 & 39 & 0.77 & 1.34 & 1.25 & 90.0 & 83.8 & 90.6 \\
 & Target 3 & 39 & 0.46 & 0.92 & 0.87 & 84.4 & 81.3 & 84.2 \\
 & \textit{all} & 117 & 0.79 & 1.15 & 1.23 & 82.2 & 78.6 & 85.1 \\
\midrule
Sperm QPM & Target 1 & 7 & 3.42 & 4.61 & 2.47 & 45.6 & 44.9 & 65.6 \\
 & Target 2 & 19 & 54.0 & 23.2 & 66.0 & 2.1 & 13.9 & 55.0 \\
 & Target 3 & 18 (17 invisible) & 77.0 & 16.6 & 64.3 & 6.0 & 7.5 & 46.4 \\
 & Target 4 & 15 & 2.58 & 3.17 & 3.67 & 73.0 & 63.0 & 83.0 \\
 & Target 5 & 19 (2 invisible) & 139.4 & 17.2 & 137.2 & 3.1 & 20.0 & 74.4 \\
 & Target 6 & 19 (11 invisible) & 69.6 & 10.5 & 72.8 & 3.8 & 23.8 & 75.7 \\
 & \textit{all} & 97 & 61.1 & 13.6 & 64.3 & 35.1 & 37.3 & 66.1 \\
\bottomrule
\end{tabular}

\end{table}

\begin{table}[htbp]
\caption{\textbf{Click for click, all models.} Differences between model and person at the same frames; the distances cover only frames in which the model placed a click. A negative difference in distance and a positive difference in APP favour the model. Brackets, 95\% intervals from 10,000 bootstrap resamples of targets. Invisible, frames in which the model reported the target as invisible.}
\resizebox{\textwidth}{!}{\begin{tabular}{@{}llcccc@{}}
\toprule
Recording & Model & Clicks (invisible) & Distance, model minus person (pixels) & APP, model minus person & APP, model \\
\midrule
Neural & Opus 5.6 & 73 (0) & $-$0.04 [$-$0.09, 0.01] & $+$0.1 [0.1, 0.1] & 93.5 [91.5, 95.6] \\
 & Sonnet 5.6 & 73 (0) & $-$0.00 [$-$0.03, 0.02] & $+$0.0 [0.0, 0.0] & 93.5 [91.5, 95.5] \\
 & Haiku 5.5 & 73 (39) & $+$0.19 [0.17, 0.50] & $-$46.0 [$-$91.8, $-$0.3] & 47.5 [3.8, 91.1] \\
Pinned & Opus 5.6 & 112 (0) & $-$0.07 [$-$0.10, $-$0.06] & $-$0.2 [$-$1.0, 0.3] & 96.3 [95.5, 97.5] \\
 & Sonnet 5.6 & 112 (0) & $-$0.02 [$-$0.14, 0.06] & $-$0.1 [$-$0.5, 0.3] & 96.4 [95.8, 96.8] \\
 & Haiku 5.5 & 112 (2) & $+$0.98 [$-$0.18, 2.58] & $-$10.4 [$-$28.1, 0.0] & 86.2 [69.2, 97.0] \\
Homeostatic & Opus 5.6 & 37 (0) & $-$1.63 [$-$4.24, 0.48] & $-$0.8 [$-$2.8, 1.3] & 62.5 [58.4, 66.7] \\
 & Sonnet 5.6 & 37 (0) & $-$0.29 [$-$0.79, 0.34] & $-$2.5 [$-$7.4, 1.3] & 60.7 [52.4, 67.0] \\
 & Haiku 5.5 & 37 (0) & $+$18.2 [0.4, 43.6] & $-$14.8 [$-$31.2, $-$1.1] & 48.4 [32.8, 62.3] \\
Freely swimming & Opus 5.6 & 117 (0) & $-$0.35 [$-$0.57, $-$0.03] & $+$3.5 [2.4, 6.2] & 82.2 [77.2, 90.0] \\
 & Sonnet 5.6 & 117 (11) & $+$6.59 [$-$0.30, 18.33] & $-$8.7 [$-$51.2, 6.8] & 69.9 [30.1, 84.4] \\
Sperm QPM & Opus 5.6 & 97 (30) & $+$47.4 [8.6, 95.0] & $-$2.2 [$-$13.5, 2.4] & 35.1 [3.2, 49.9] \\
\bottomrule
\end{tabular}
}
\end{table}

\begin{table}[htbp]
\caption{\textbf{Tracks of the model alone, per target.} APP, average point precision (\%). Human starts, number of human starting points, each of which is the person's first click or, for H5, the position of the manual reference in the first frame. Tracks with a 0 started from marks of Claude Opus (Methods). Ref. clicks, tracks through the reference positions at the same frames. Flow only, the track that optical flow alone carries on from the start. Better rule, the rule with the higher pooled score on that recording (template rule on Neural, nearest-spot rule elsewhere). The last two columns describe the person's RIPPLE tracks over the whole recording, and dashes there mark neurons that are missing from the person's final session.}
\small\centering\begin{tabular}{@{}llccccccccc@{}}
\toprule
Recording & Target & Human & Opus & second & Sonnet & ref. & better & flow & \multicolumn{2}{c}{Person with RIPPLE} \\
 & & starts & 5.6 & run & 5.6 & clicks & rule & only & APP & clicks \\
\midrule
Neural & Target 1 & 1 & 87.3 & 86.9 & 86.6 & 86.9 & 27.1 & 3.7 & 95.2 & 42 \\
 & Target 2 & 0 & 89.7 & 89.2 & 89.6 & 90.0 & 83.1 & 25.2 & 95.5 & 33 \\
 & H1 & 0 & 97.0 & 97.0 & 96.8 & 96.1 & 82.6 & 47.1 & -- & -- \\
 & H2 & 0 & 97.4 & 97.4 & 96.9 & 96.9 & 89.3 & 29.4 & -- & -- \\
 & H3 & 0 & 99.6 & 99.6 & 99.8 & 99.4 & 92.7 & 75.2 & -- & -- \\
 & H4 & 0 & 96.9 & 97.0 & 96.9 & 97.3 & 87.6 & 20.2 & -- & -- \\
 & H5 & 1 & 88.1 & 88.8 & 88.5 & 89.1 & 84.5 & 52.0 & -- & -- \\
 & H6 & 0 & 94.1 & 94.3 & 94.8 & 94.3 & 90.6 & 23.5 & -- & -- \\
 & \textit{all} & 2 & 93.8 & 93.7 & 93.7 & 93.7 & 79.7 & 34.6 & 95.4 & 75 \\
\midrule
Pinned & Target 1 & 1 & 97.3 & 97.0 & 97.0 & 97.4 & 90.1 & 23.7 & 97.2 & 46 \\
 & Target 2 & 1 & 98.0 & 98.1 & 98.0 & 98.5 & 46.6 & 56.8 & 96.4 & 26 \\
 & Target 3 & 1 & 96.6 & 96.6 & 96.2 & 96.8 & 97.3 & 24.3 & 97.2 & 44 \\
 & \textit{all} & 3 & 97.3 & 97.2 & 97.0 & 97.6 & 78.0 & 35.0 & 96.9 & 116 \\
\midrule
Homeostatic & Target 1 & 1 & 58.8 & 59.6 & 59.6 & 63.3 & 8.3 & 13.7 & 66.2 & 4 \\
 & Target 2 & 1 & 62.1 & 60.8 & 61.3 & 67.9 & 62.5 & 46.3 & 66.2 & 7 \\
 & Target 3 & 1 & 69.6 & 70.4 & 69.2 & 72.9 & 5.4 & 9.2 & 72.5 & 5 \\
 & Target 4 & 1 & 45.8 & 49.2 & 52.1 & 66.7 & 8.3 & 7.5 & 51.2 & 9 \\
 & Target 5 & 1 & 62.1 & 61.7 & 63.7 & 72.1 & 60.4 & 33.8 & 60.0 & 5 \\
 & Target 6 & 1 & 68.3 & 66.7 & 64.2 & 72.9 & 67.5 & 20.8 & 65.8 & 5 \\
 & Target 7 & 1 & 78.8 & 77.9 & 81.2 & 85.8 & 75.0 & 46.2 & 55.8 & 2 \\
 & Target 8 & 1 & 77.5 & 76.7 & 77.1 & 78.3 & 77.5 & 75.4 & 77.5 & 1 \\
 & Target 9 & 1 & 74.2 & 74.2 & 73.3 & 80.0 & 75.4 & 33.3 & 59.2 & 2 \\
 & Target 10 & 1 & 71.2 & 72.9 & 73.3 & 77.1 & 70.8 & 14.2 & 66.2 & 7 \\
 & \textit{all} & 10 & 66.8 & 67.0 & 67.5 & 73.7 & 51.1 & 30.0 & 64.1 & 47 \\
\midrule
Freely swimming & Target 1 & 1 & 71.9 & 71.6 & 69.3 & 76.4 & 21.5 & 2.9 & 72.0 & 97 \\
 & Target 2 & 1 & 76.5 & 76.9 & 16.0 & 77.0 & 4.2 & 4.1 & 80.6 & 109 \\
 & Target 3 & 1 & 66.4 & 64.6 & 8.6 & 70.1 & 1.8 & 1.3 & 75.6 & 146 \\
 & \textit{all} & 3 & 71.5 & 70.9 & 34.8 & 74.6 & 10.3 & 2.7 & 75.6 & 352 \\
\bottomrule
\end{tabular}

\end{table}

\begin{figure}[p]
\centering\includegraphics[width=\textwidth]{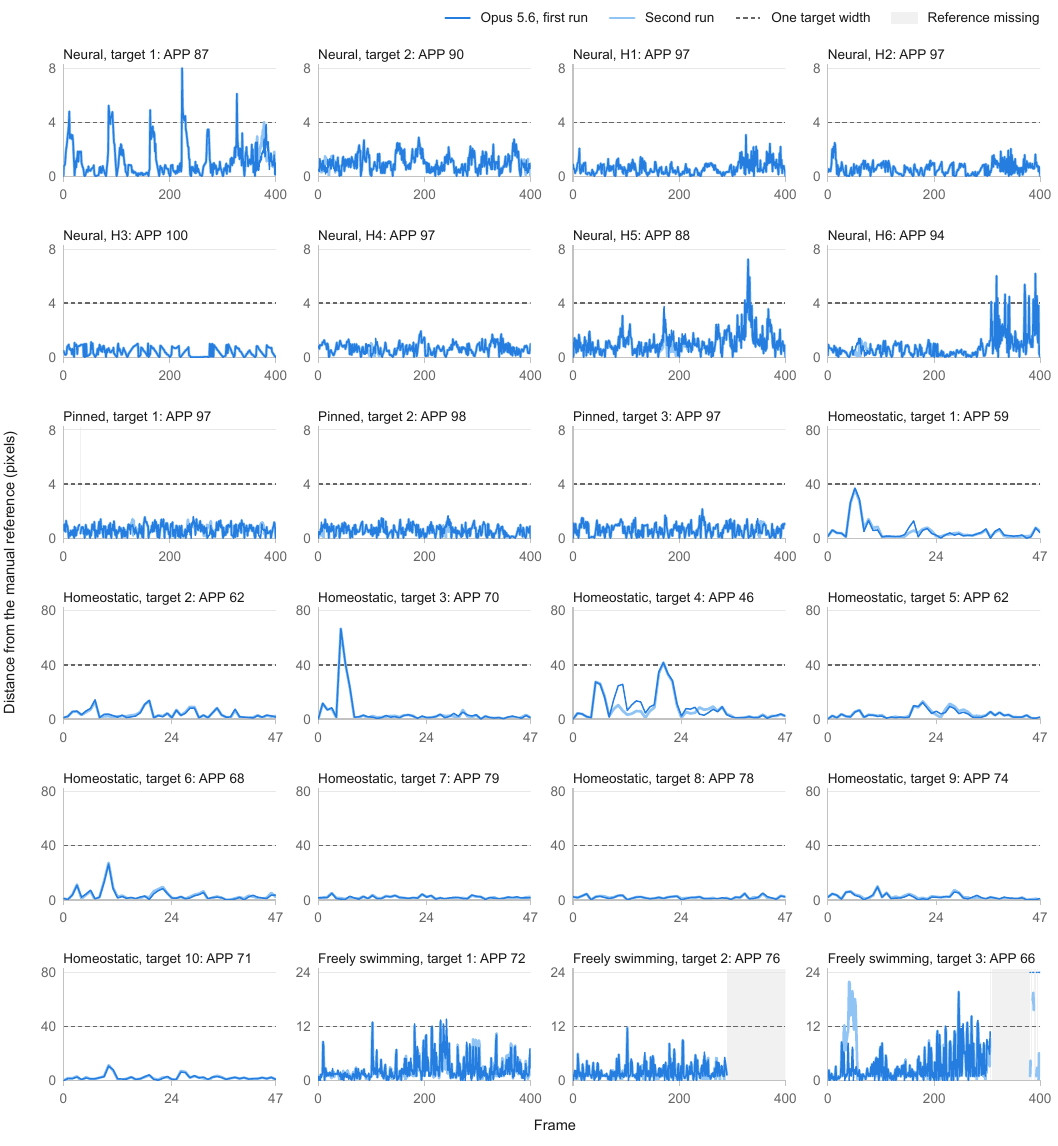}
\caption{\textbf{Distance between each track of the model alone and the manual reference.} Opus 5.6, first run (dark) and second run (light, behind). APP refers to the first run. The axis ends at two target widths; larger distances lie on its upper edge. On Freely swimming \clytia{}, target 3 vanished behind the wall of the dish and reappeared in frame 380, outside the view of the first run. Only the second run had kept the animal in view and found the target again.}
\end{figure}

\clearpage
\begin{table}[!h]
\caption{\textbf{Scores of automatic trackers against three sets of tracks.} APP, average point precision (\%) of each tracker against the manual reference, against the tracks that Opus 5.6 made alone, and against the person's RIPPLE tracks. Kendall's $\tau_b$ and the mean absolute difference compare the scores under each set of tracks with the scores under the manual reference. All trackers that use optical flow compute it at full resolution. The scores on Neural \clytia{} are for targets 1 and 2 and H1 to H5. The SLEAP row has dashes for recordings on which SLEAP had not covered all our targets. The person's column has dashes for Neural \clytia{}, where the person's tracks cover only two of the seven neurons.}
\resizebox{\textwidth}{!}{\begin{tabular}{@{}lcccccccccccc@{}}
\toprule
 & \multicolumn{3}{c}{Neural (7 targets)} & \multicolumn{3}{c}{Pinned (3 targets)} & \multicolumn{3}{c}{Homeostatic (10 targets)} & \multicolumn{3}{c}{Freely swimming (3 targets)} \\
\cmidrule(lr){2-4}\cmidrule(lr){5-7}\cmidrule(lr){8-10}\cmidrule(lr){11-13}
Tracker & manual & Opus & person & manual & Opus & person & manual & Opus & person & manual & Opus & person \\
\midrule
TrackMate & 61.5 & 60.9 & -- & 59.5 & 58.8 & 57.8 & 5.6 & 4.7 & 5.2 & 3.1 & 2.7 & 2.6 \\
LocoTrack & 61.4 & 61.9 & -- & 96.3 & 96.3 & 93.8 & 4.0 & 4.2 & 4.0 & 5.8 & 6.5 & 6.1 \\
SLEAP & -- & -- & -- & 88.1 & 89.8 & 87.8 & -- & -- & -- & -- & -- & -- \\
Dense inverse search flow & 35.8 & 36.4 & -- & 35.0 & 35.5 & 35.0 & 30.0 & 26.0 & 28.1 & 2.7 & 2.9 & 2.5 \\
Farneb\"ack flow & 65.9 & 67.4 & -- & 73.7 & 74.6 & 73.5 & 8.5 & 7.6 & 8.7 & 11.1 & 11.6 & 11.7 \\
Lucas--Kanade & 80.2 & 79.5 & -- & 72.4 & 74.3 & 73.2 & 21.2 & 17.7 & 17.2 & 8.9 & 9.2 & 9.3 \\
Template, first frame & 83.5 & 79.8 & -- & 63.7 & 62.4 & 62.6 & 43.5 & 39.8 & 37.1 & 8.4 & 7.6 & 7.5 \\
Template, previous frame & 47.0 & 46.2 & -- & 41.5 & 41.8 & 41.8 & 29.6 & 26.5 & 28.4 & 3.0 & 3.0 & 2.7 \\
Nearest spot & 75.2 & 71.6 & -- & 79.3 & 77.8 & 77.9 & 20.7 & 20.8 & 17.9 & 3.0 & 2.8 & 2.6 \\
Phase correlation & 52.6 & 53.5 & -- & 56.1 & 56.4 & 56.4 & 13.3 & 12.5 & 13.3 & 1.0 & 1.0 & 0.8 \\
Multiple-instance learning & 54.5 & 51.0 & -- & 8.0 & 7.9 & 7.7 & 17.2 & 16.3 & 16.6 & 14.1 & 14.2 & 13.8 \\
\midrule
Kendall's $\tau_b$ &  & 0.91 & -- &  & 1.00 & 1.00 &  & 0.91 & 0.91 &  & 0.81 & 0.90 \\
Mean absolute difference &  & 1.6 & -- &  & 0.8 & 0.8 &  & 1.8 & 1.8 &  & 0.3 & 0.4 \\
$\tau_b$ / mean difference, second run & \multicolumn{3}{c}{0.91 / 1.6} & \multicolumn{3}{c}{1.00 / 0.8} & \multicolumn{3}{c}{0.91 / 1.7} & \multicolumn{3}{c}{0.81 / 0.3} \\
$\tau_b$ / mean difference, Sonnet 5.6 & \multicolumn{3}{c}{0.87 / 1.5} & \multicolumn{3}{c}{1.00 / 1.0} & \multicolumn{3}{c}{0.91 / 1.9} & \multicolumn{3}{c}{0.76 / 0.9} \\
\bottomrule
\end{tabular}
}
\end{table}

\note{3}{Calcium traces}

The RIPPLE study reads the calcium signal of a neuron at the tracked pixel. We compared traces read in this way with the trace along the manual track ($\Delta F/F_0$, Pearson correlation, median over neurons). For the tracks of the model alone, the median correlation was 0.61 on eight neurons. For the manual tracks themselves, shifted by one pixel to the right, to the left, down and up, it was only 0.09, 0.12, 0.20 and 0.29. The brightness of a neuron four pixels wide changes steeply from one pixel to the next, so a trace from a single pixel is not a useful test of tracks that agree within a pixel. When we averaged the brightness over a disc one target width across, the shifted manual tracks reached 0.66, 0.76, 0.67 and 0.70, and the model's tracks reached 0.70.

The person's RIPPLE tracks exist for only two of the eight neurons. On these two, the person's tracks reached 0.59 at a single pixel and 0.77 with averaging, whereas the model's tracks reached 0.45 and 0.57. The model's tracks thus reproduced these two traces less well than the person's tracks did. The person's tracks also contain more clicks after the start, 41 and 32 against 20 each for the model's tracks.

\note{4}{The open recording and lost tracks}

\textit{Dividing cells.} Opus and Sonnet each followed 20 lineages of C2C12 cells, ten in each part of the recording (Supplementary Table~6 and Supplementary Fig.~3). The nearest other cell lay 58 pixels from the followed one in the first part and 47 pixels in the second (medians over frames). It came within two target widths in 11 and 10\% of the frames. The 20 lineages go back to 15 cells (Methods) and so form 15 families. When we resampled families instead of lineages, the 95\% interval of the percentage of frames on the right cell changed little. Over both parts, it ran from 98.6 to 99.4\% for Opus and from 78.8 to 97.8\% for Sonnet, compared with 98.6 to 99.5\% and 81.3 to 97.8\% for lineages (Supplementary Table~6).

In the first part, Opus kept all ten lineages in its first run. It was off the right cell in 27 of 3,592 frames, and 26 of these lie at most nine frames before or four frames after a division. Around a division, a cell rounds up and moves so far between two clicks that optical flow loses it. The reference clicks missed 30 frames, all of them around divisions as well.

The second run of Opus lost lineage L7, which starts from one of two touching cells. From frame 10 to 50, the model clicked near their border, and in frame 30 its click lay closer to the marker of the neighbour, with a confidence of 0.90. The track lay nearer to the neighbour in nine of the 100 frames that this lineage spans, all between frames 28 and 38. When the cells had parted in frame 60, the model clicked the followed cell and stayed on it. The tracks of the two runs were at most 2.2 pixels apart on this lineage, so a comparison between them does not reveal the loss. Sonnet lost the same lineage and followed the neighbour from frame 50 on, with a confidence of 0.75 to 0.95.

In the second part, Opus again kept all ten lineages. It was off the right cell in 40 of 3,417 frames. Of these, 20 lie at most seven frames before or four frames after a division. Another 12 belong to L11, where debris covered the cell, and five to the last frames of L12, which the reference clicks missed as well. The other three belong to L20, 9 to 13 frames after a division. Opus passed 11 of the 12 divisions. After the remaining one, in L13, its first click fell midway between the daughters, and from the next click on, it followed the upper one.

In L20, Opus followed the lower daughter, although the task text had asked for the upper one. In frame 50 of this part, ten frames after the division, the two daughters were 12 pixels apart. The upper one was only 3 pixels higher and close to the dark edge of a neighbour. Opus clicked the lower one and wrote that the image motion linked this daughter to the upper half of the dividing cell. It stayed on this daughter with a confidence of 0.47 to 0.65. The upper daughter, however, lay 18 pixels higher in the next clicked frame and 42 pixels higher in the clicked frame after that. Sonnet chose the same daughter but corrected this in frame 70, when it moved to the upper one. At the next division on the line that Opus followed, the two daughters changed places between the first and the second clicked frame. The daughter that Opus followed was the lower one in the first of these frames, which decides the score (Methods), so it counts as the lower daughter again.

Opus thus took the upper daughter after 24 of the 26 divisions that it passed in its first runs and after all 15 in its second run. Sonnet took it after all 24 divisions that it passed. When only the upper daughter counts, Opus was on the right cell in 94.4\% of the frames of both parts and kept 19 of 20 lineages. By this measure, 36 of its 700 clicks were wrong, 34 of them in L20. The scores of Sonnet and of the second run of Opus stay the same.

Sonnet lost five lineages of the second part. In L16, it moved to a touching neighbour in frame 50 and stayed there, with a confidence of 0.65 to 0.97. In L17, it clicked a bright particle beside the cell in eight views, with a confidence of at most 0.65, and then reported the target as invisible in all 30 remaining views. In L11, L19 and L20, it was off the right cell for 35, 7 and 25 frames and then returned.

Three lineages of the first part, L1 to L3, have a second manual annotation, which gives a rough idea of how much people may disagree on these cells. It was 4.8, 2.4 and 8.6 pixels (median over frames) from the first annotation, our manual reference, and the tracks of Opus were 2.4, 1.6 and 2.1 pixels from this reference. By the score of Supplementary Table~6, the second annotation was on the right cell in 89, 100 and 71\% of the frames, and Opus in 100, 99.8 and 99.8\%. The marker nearest to the second annotation always belonged to the right cell, so this annotation missed a frame only when it was more than 13 pixels from that marker. In the annotation file, the first annotation is labelled ``Annotate DarkSpot Center'' and the second ``Annotate Cell Center'', so the two may mark different points of a cell. Distances and scores may therefore overstate how much people disagree. With the limit of 13 pixels, a point on the right cell also counts as an error when it lies farther than that from the marker.

The recording comes with a file of automatic tracks that carries the date 3 February 2010. All of these tracks lay more than 13 pixels from the starting positions of L5, L7, L8, L17 and L19, so these lineages count as 0\%. On the other 15, the tracks were on the right cell in 85.1\% of the frames in the first part and in 71.1\% in the second.

\textit{Wrong clicks.} A click is wrong when it lies off target or, on the C2C12 cells, off the right cell. We counted all wrong clicks in the tests of the model alone. Opus placed ten in its first and second runs, four on the C2C12 cells and six on the jellyfish recordings, and Sonnet placed 129.

On the C2C12 cells, Opus placed three wrong clicks among 700 in its first runs. In L11, where debris covered part of the cell, its click in frame 310 of the second part lay 16 pixels from the marker (confidence 0.85). In L13 and L20, it clicked between two daughters, 4 and 13 frames after they had separated (confidence 0.86 and 0.57). Its second run on the first part placed one wrong click, the one on L7 in frame 30. Sonnet placed 43 wrong clicks on the C2C12 cells, 34 of them with a confidence of 0.7 or more. This count leaves out 16 clicks that it placed after the cell had left the image.

On the jellyfish recordings, the first run of Opus placed one wrong click, in frame 20 on target 4 of Homeostatic \clytia{}, where the cell body had stretched into two lobes. The model clicked the brighter lobe, with a confidence of 0.76, whereas the reference marked the dimmer one, 42 pixels away, as the person did in the next frame. The second run repeated this click with a confidence of 0.75. It also placed four wrong clicks on a look-alike organ on Freely swimming \clytia{}, with a confidence of 0.88 to 0.90. Sonnet placed 86 wrong clicks on the jellyfish recordings, all on Freely swimming \clytia{}, and stated a confidence of 0.7 or more for 43 of them.

\textit{Second run on Freely swimming \clytia{}.} Both runs of Opus lost target 3, which moved behind the wall of the dish. In the first run, the model reported the target as invisible from frame 304 on. Without new clicks, the track and the views stayed at the wall, and by frame 364 the animal had left even the wide view. The target reappeared in frame 380, 301 pixels from the centre of the view. In the second run, the model went wrong earlier, after the ring of organs to which the target belongs had turned edge-on around frame 28. In the six views from frame 32 to 52, it clicked another organ of this ring, 9 to 22 pixels away, with a confidence of 0.78 to 0.90, and four of these clicks were off target. It returned to its target at frame 56. Later, while the wall hid the target, the model clicked on the edge of the dish, with a confidence of at most 0.68. The views followed the animal, and the model was on target again in frame 380. The track of the second run was off target in 7.9\% of the frames, against 6.3\% in the first run.

\textit{Signs of a lost track.} On the jellyfish recordings, Opus lost one of the 24 targets in both runs (Freely swimming \clytia{}, target 3), and Sonnet lost this target and target 2. The disagreement of the two models flagged both of these targets, and that of the two runs of Opus flagged target 3 (Supplementary Table~7). In the first run of Opus on these recordings, 85 of the 700 views were doubtful, that is, the model stated a confidence below 0.7 or reported the target as invisible. In the second run, 82 were doubtful.

\unskip{}

\begin{table}[htbp]
\caption{\textbf{Dividing C2C12 cells in an open recording.} Right cell, percentage of frames in which the nearest reference marker of any cell belongs to the followed line of descent and lies within one target width, with 95\% intervals from bootstrap resamples of lineages. Kept, lineages with at least 95\% of the frames on the right cell. Divisions, number of divisions that the track passed, which means that it was right in the last clicked frame before the division and in the first one after it. Their total differs between rows because we score each track on the line of descent that suits it best. Upper rows, annotators and rules that click every 10 frames. Lower rows, trackers that run uncorrected, among them the published automatic tracks that come with the recording\cite{ker2018}. Dashes mark values that are missing because the second run covers only the first part. The first part holds 3,592 scored frames, the second 3,417. Upper daughter only, the same two measures over both parts when only the upper daughter counts. The task text told the models to follow the upper daughter, and the reference clicks do so as well, but the rules and the trackers had no such instruction.}
\resizebox{\textwidth}{!}{\begin{tabular}{@{}lccccccccccc@{}}
\toprule
 & \multicolumn{3}{c}{First part, 10 lineages} & \multicolumn{3}{c}{Second part, 10 lineages} & \multicolumn{3}{c}{Both parts} & \multicolumn{2}{c}{Upper daughter only} \\
\cmidrule(lr){2-4}\cmidrule(lr){5-7}\cmidrule(lr){8-10}\cmidrule(l){11-12}
Annotator or tracker & Right cell & Kept & Divisions & Right cell & Kept & Divisions & Right cell & Kept & Divisions & Right cell & Kept \\
\midrule
Opus 5.6 & 99.2 [98.6, 99.7] & 10 & 15 of 15 & 98.8 [98.1, 99.5] & 10 & 11 of 12 & 99.0 [98.6, 99.5] & 20 & 26 of 27 & 94.4 & 19 \\
Opus 5.6, second run & 99.0 [98.1, 99.6] & 9 & 15 of 15 & -- & -- & -- & -- & -- & -- & -- & -- \\
Sonnet 5.6 & 96.9 [91.9, 99.3] & 9 & 15 of 15 & 84.8 [67.3, 97.6] & 5 & 9 of 12 & 91.0 [81.3, 97.8] & 14 & 24 of 27 & 91.0 & 14 \\
Reference clicks & 99.2 [98.6, 99.6] & 10 & 15 of 15 & 99.6 [99.1, 99.9] & 10 & 12 of 12 & 99.4 [99.0, 99.7] & 20 & 27 of 27 & 99.4 & 20 \\
Nearest-spot rule & 48.6 [29.2, 69.5] & 2 & 3 of 15 & 66.2 [41.9, 86.4] & 4 & 7 of 13 & 57.1 [40.9, 72.5] & 6 & 10 of 28 & 39.1 & 3 \\
Template rule & 29.0 [18.3, 40.2] & 0 & 3 of 16 & 16.7 [10.2, 24.3] & 0 & 0 of 12 & 22.9 [16.0, 30.2] & 0 & 3 of 28 & 20.4 & 0 \\
\midrule
Published automatic tracks & 64.4 [37.8, 87.1] & 4 & 10 of 16 & 60.8 [34.4, 84.8] & 4 & 4 of 13 & 62.7 [44.5, 79.9] & 8 & 14 of 29 & 42.7 & 2 \\
Dense inverse search flow & 26.8 [14.1, 41.5] & 1 & 2 of 16 & 25.6 [13.8, 38.9] & 0 & 3 of 12 & 26.2 [17.2, 36.3] & 1 & 5 of 28 & 19.8 & 1 \\
Farneb\"ack flow & 27.5 [14.5, 42.7] & 1 & 3 of 17 & 36.8 [21.4, 53.4] & 0 & 4 of 12 & 32.0 [21.5, 43.5] & 1 & 7 of 29 & 23.4 & 1 \\
Lucas--Kanade & 21.1 [12.9, 30.0] & 0 & 3 of 16 & 27.3 [17.4, 37.9] & 0 & 2 of 12 & 24.2 [17.5, 31.3] & 0 & 5 of 28 & 22.9 & 0 \\
Multiple-instance learning & 44.6 [30.7, 57.3] & 0 & 3 of 17 & 35.4 [22.2, 50.4] & 0 & 2 of 12 & 40.0 [29.9, 49.8] & 0 & 5 of 29 & 26.9 & 0 \\
Nearest spot & 49.3 [28.4, 71.2] & 2 & 3 of 16 & 46.4 [24.3, 68.8] & 2 & 4 of 12 & 47.9 [32.5, 63.3] & 4 & 7 of 28 & 32.3 & 0 \\
Phase correlation & 15.7 [9.1, 23.2] & 0 & 2 of 17 & 16.6 [8.1, 27.7] & 0 & 1 of 12 & 16.1 [10.7, 22.9] & 0 & 3 of 29 & 13.8 & 0 \\
Template, first frame & 17.3 [11.2, 24.0] & 0 & 0 of 18 & 10.3 [5.6, 15.9] & 0 & 0 of 12 & 13.8 [9.7, 18.4] & 0 & 0 of 30 & 11.8 & 0 \\
Template, previous frame & 31.1 [15.6, 48.3] & 1 & 2 of 16 & 34.7 [22.9, 46.6] & 0 & 1 of 12 & 32.9 [23.0, 43.4] & 1 & 3 of 28 & 25.7 & 1 \\
\bottomrule
\end{tabular}
}
\end{table}

\begin{figure}[p]
\centering\includegraphics[width=\textwidth]{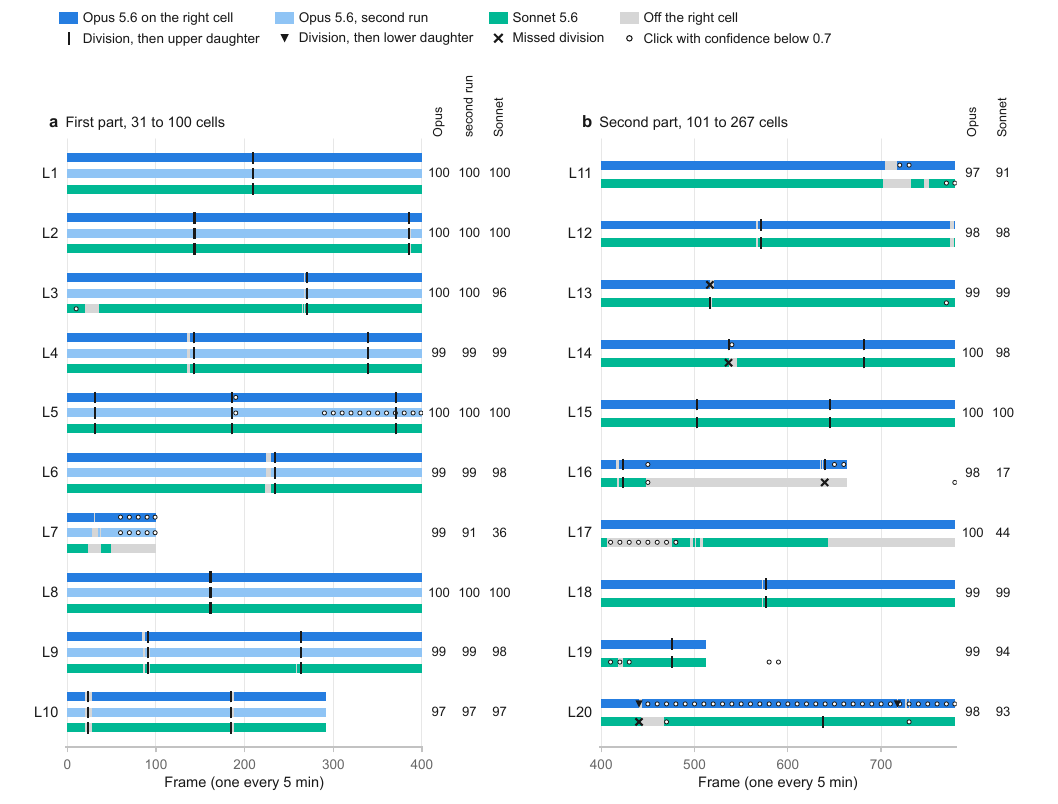}
\caption{\textbf{The 20 tested lineages of the open recording, frame by frame.} Bars, frames in which the track is on the right cell; grey, frames in which it is off. White circles, clicks with a stated confidence below 0.7. A track passes a division when it is right in the last clicked frame before the division and in the first one after it. Bars end where the reference ends or where the cell leaves the image. Circles beyond the end of a bar, clicks after the cell had left the image. Numbers beside the bars, percentage of frames on the right cell. \textbf{a}, First part. \textbf{b}, Second part; its axis counts frames from the start of the recording, whereas Supplementary Note~4 counts them from the start of the part.}
\end{figure}

\begin{table}[htbp]
\caption{\textbf{Lost tracks and disagreement between two sets of tracks.} A target counts as lost when its track is farther than one target width from the reference or, on the C2C12 cells, off the right cell in more than 5\% of the frames. It counts as flagged when the two tracks are more than one target width apart in more than 5\% of the frames. We had planned the count for the first set and added the count for either set after seeing the results.}
\resizebox{\textwidth}{!}{\begin{tabular}{@{}lcccccccc@{}}
\toprule
 & & & \multicolumn{3}{c}{Count for the first set} & \multicolumn{3}{c}{Count for either set} \\
\cmidrule(lr){4-6}\cmidrule(l){7-9}
 & & & & lost and & flagged, & & lost and & flagged, \\
First set against second set & Targets & Flagged & lost & flagged & kept & lost & flagged & kept \\
\midrule
Opus 5.6 / Sonnet 5.6, jellyfish & 24 & 2 & 1 & 1 & 1 & 2 & 2 & 0 \\
Opus 5.6 / Sonnet 5.6, C2C12 cells, both parts & 20 & 5 & 0 & 0 & 5 & 6 & 5 & 0 \\
Opus 5.6 / its second run, jellyfish & 24 & 1 & 1 & 1 & 0 & 1 & 1 & 0 \\
Opus 5.6 / its second run, C2C12 cells, first part & 10 & 0 & 0 & 0 & 0 & 1 & 0 & 0 \\
\bottomrule
\end{tabular}
}
\end{table}

\begin{table}[htbp]
\caption{\textbf{Time and cost of the model's work.} Views, all views that the model answered in one test. Time per view, the total time of the agents in a test, each timed from its first to its last message, divided by the number of views. Cost, the logged token counts, including cached input, at the list prices of 22 December 2026 (\url{https://platform.claude.com/docs/en/about-claude/pricing}). For comparison, the person needed 5.7, 5.1, 4.7, 6.9 and 4.7~s per click on Neural, Pinned, Homeostatic, Freely swimming \clytia{} and Sperm QPM, according to the session files of the RIPPLE study\cite{zimianitis2026}. For the last two recordings, these files add up to 41 and 42~min of the person's work, whereas the results table of that study lists 14 and 76~min.}
\resizebox{\textwidth}{!}{\begin{tabular}{@{}llccccc@{}}
\toprule
Test & Recording & Views & Time per view (s) & Longest session (min) & Output tokens per view & Cost per view (US\$) \\
\midrule
\multicolumn{7}{@{}l}{\textbf{Opus 5.6}} \\
Click for click & Neural & 73 & 7.0 & 5.4 & 657 & 0.060 \\
 & Pinned & 113 & 6.0 & 4.7 & 490 & 0.056 \\
 & Homeostatic & 37 & 15.4 & 9.5 & 1,781 & 0.069 \\
 & Freely swimming & 117 & 12.3 & 9.9 & 1,309 & 0.082 \\
 & Sperm QPM & 98 & 47.5 & 55.2 & 5,668 & 0.199 \\
Model alone & Neural & 160 & 4.9 & 4.4 & 463 & 0.040 \\
 & Pinned & 120 & 5.5 & 3.9 & 446 & 0.054 \\
 & Homeostatic & 120 & 5.4 & 5.9 & 570 & 0.036 \\
 & Freely swimming & 300 & 19.9 & 43.8 & 2,348 & 0.117 \\
 & C2C12 cells, first part & 370 & 8.1 & 6.1 & 545 & 0.057 \\
 & C2C12 cells, second part & 380 & 8.7 & 6.8 & 645 & 0.061 \\
Model alone, second run & Neural & 160 & 4.7 & 4.2 & 489 & 0.040 \\
 & Pinned & 120 & 5.0 & 3.7 & 455 & 0.055 \\
 & Homeostatic & 120 & 7.5 & 10.8 & 827 & 0.046 \\
 & Freely swimming & 300 & 21.9 & 52.7 & 2,581 & 0.129 \\
 & C2C12 cells, first part & 370 & 8.0 & 5.9 & 550 & 0.057 \\
\multicolumn{7}{@{}l}{\textbf{Sonnet 5.6}} \\
Click for click & Neural & 73 & 4.8 & 3.4 & 348 & 0.026 \\
 & Pinned & 113 & 4.3 & 3.4 & 307 & 0.025 \\
 & Homeostatic & 37 & 3.0 & 1.8 & 291 & 0.013 \\
 & Freely swimming & 117 & 5.3 & 4.1 & 441 & 0.027 \\
Model alone & Neural & 160 & 2.9 & 2.0 & 246 & 0.016 \\
 & Pinned & 120 & 4.1 & 2.8 & 287 & 0.025 \\
 & Homeostatic & 120 & 2.8 & 2.4 & 266 & 0.014 \\
 & Freely swimming & 300 & 5.2 & 9.5 & 443 & 0.026 \\
 & C2C12 cells, first part & 370 & 5.0 & 3.5 & 291 & 0.025 \\
 & C2C12 cells, second part & 380 & 5.2 & 3.6 & 306 & 0.025 \\
\multicolumn{7}{@{}l}{\textbf{Haiku 5.5}} \\
Click for click & Neural & 73 & 3.7 & 2.4 & 433 & 0.005 \\
 & Pinned & 113 & 4.4 & 3.8 & 648 & 0.006 \\
 & Homeostatic & 37 & 5.4 & 3.3 & 1,133 & 0.005 \\
\bottomrule
\end{tabular}
}
\end{table}

\begin{table}[htbp]
\caption{\textbf{Where annotators click on a target.} APP, average point precision (\%) of the original tracks. Track centred, the same after we moved each point of the track to the centre of its spot. Both centred, the same after we also moved each point of the manual reference to the centre of its spot. The centre is the nearest extremum of a difference-of-Gaussians filter within half a target width. In parentheses, the median distance between the reference and that centre. A position that lacks such an extremum stays in place and counts as a distance of 0.}
\small\centering\begin{tabular}{@{}llcccc@{}}
\toprule
Recording (reference to spot centre) & Annotator & Targets & APP & APP, track centred & APP, both centred \\
\midrule
Neural (0.40 pixels) & Person with RIPPLE & 2 & 95.4 & 97.6 & 98.1 \\
 & Opus 5.6 alone & 8 & 93.8 & 97.1 & 97.6 \\
 & Sonnet 5.6 alone & 8 & 93.7 & 97.0 & 97.5 \\
\midrule
Pinned (0.42 pixels) & Person with RIPPLE & 3 & 96.9 & 98.8 & 99.2 \\
 & Opus 5.6 alone & 3 & 97.3 & 99.2 & 99.5 \\
 & Sonnet 5.6 alone & 3 & 97.0 & 99.1 & 99.4 \\
\midrule
Homeostatic (1.75 pixels) & Person with RIPPLE & 10 & 64.1 & 73.0 & 99.6 \\
 & Opus 5.6 alone & 10 & 66.8 & 71.0 & 96.9 \\
 & Sonnet 5.6 alone & 10 & 67.5 & 71.2 & 97.3 \\
\midrule
Freely swimming (0.59 pixels) & Person with RIPPLE & 3 & 75.6 & 73.5 & 83.3 \\
 & Opus 5.6 alone & 3 & 71.5 & 70.1 & 78.9 \\
 & Sonnet 5.6 alone & 3 & 34.8 & 34.8 & 36.9 \\
\bottomrule
\end{tabular}

\end{table}

\note{5}{Analysis plan and additions}

We wrote the analysis plan on 22 December 2026, before we computed any result of the new runs, and stored its SHA-256 hash after each change. We knew the recordings from earlier work and had already seen how far the person's clicks lay from the manual reference. The plan fixed the targets, the click-for-click test, the test of the model alone on Neural, Pinned and Homeostatic \clytia{}, the ranking of trackers, the readouts, the centring and the flags. We then made the following changes and additions. Those in items 9 to 11, 15 and 17 followed reviews of the draft by AI agents.

\begin{enumerate}\small\setlength{\itemsep}{1pt}\setlength{\parsep}{0pt}\setlength{\parskip}{0pt}
\item Before any scoring, we added the two rules at the model's frames and chose the targets for the ranking of trackers. While the first sessions ran, we also corrected the order in which our annotation program accepted its arguments, which did not change the views, the task text or the logic.
\item After the first results on Neural, Pinned and Homeostatic \clytia{}, we added Sonnet 5.6 alone and the reference clicks. We also added Opus alone on Freely swimming \clytia{}, because Opus had clicked as accurately as the person on that recording.
\item After the first results on these recordings, we ran Opus, and later Sonnet, on two recordings of the Cell Tracking Challenge, in 20 sessions in all. We leave these sessions out because the conditions of the challenge require permission, which we have not yet requested (Methods). In the deposited plan, we blanked two statements about their results.
\item After the first results, we added the second run of Opus on Neural, Pinned and Homeostatic \clytia{}, and flow at full resolution on Homeostatic \clytia{} for all annotators alike. With flow at a quarter of the resolution, tracks through the person's own clicks reached an APP of 40.8 instead of 63.2.
\item After the first results and outside the plan, we added the one-pixel shift and the averages in Supplementary Note~3, and the split of the sperm targets into heads and tails.
\item After the click-for-click results, we added the distances between model and person.
\item After Opus's results on Freely swimming \clytia{}, we ran Sonnet on the same recording, in both tests.
\item When all other results at that time were in, we counted the targets that either of two models lost, and the views in which the model stated a low confidence or reported the target as invisible.
\item After a review of the draft, we ran dense inverse search flow on Homeostatic \clytia{} at full resolution. The APP of this tracker then rose from 10.5 to 30.0, and Kendall's $\tau_b$ fell from 0.96 to 0.91 for both Opus and the person. For Neural target 1, we used the final version of the person's track (Supplementary Note~1). We also described the distance between track and reference before each click, the confidence of wrong clicks, and the calcium traces of the two neurons that the person had tracked.
\item After the same review, we added the second run of Opus on Freely swimming \clytia{} and entered it in the plan before its first answer. Because this run followed a look-alike with high confidence, we then extended the counts of low confidence and of wrong clicks to the second runs.
\item After a check of the draft against the data, we shifted the manual tracks in all four directions instead of one. We also described the tracks close to the limit of 5\% and the tools that the annotating agents could use. No score of a model changed.
\item After all results on the RIPPLE recordings, we ran Opus and Sonnet on the first part of the open recording. Before any view of this recording, the plan fixed the lineages, the interval, all sizes, the task text and the scoring.
\item After the results of the first part, we added a second run of Opus on it, because the result of a single run can be due to chance. We also added the second part of the recording, because it contains more cells. We used the same settings in both parts and entered both tests in the plan before the first view of each.
\item After the results of both parts, we added the stricter score in Supplementary Table~6, because Opus had followed the lower daughter in L20.
\item After another check of the draft against the data, we added the intervals for families of lineages, the wrong clicks when only the upper daughter counts, and the score of the published automatic tracks on the 15 lineages at whose starting cell one of these tracks begins (Supplementary Note~4). We also added two results that we had left out, namely the share of divisions with the upper daughter, which was part of the plan, and the score of the second manual annotation. No score of a model changed.
\item After a check of the text against the data on 23 December, we added targets 1 and 2 to the ranking of trackers on Neural \clytia{}. We had ranked the trackers on H1 to H5 only, because we had overlooked a second stored run of LocoTrack that covers targets 1 and 2. The APP of the best tracker against the manual reference fell from 95.5 to 83.5. The best tracker stayed the same, both against the manual reference and against the model's tracks, and $\tau_b$ stayed at 0.91. LocoTrack has no run on H6. On all eight neurons, the other nine trackers gave a $\tau_b$ of 1.00, and the two best were 0.1 points apart against the model's tracks. Against the second run of Opus on these eight neurons, $\tau_b$ was 0.94, and Lucas--Kanade came first by 0.01 points. Against Sonnet's tracks of the seven neurons, Lucas--Kanade also came first by 0.01 points.
\item After a further review, we added the number of kept targets under stricter limits (Methods).
\end{enumerate}

\textit{Planned analyses outside the main text.} The plan also covered a loop in which the model chooses among marked positions instead of clicking. This paper is about models that click, so we report these analyses only here. In this loop, a program marked frames in which a track looked unreliable and proposed up to six positions in each of them. The model chose one, and a simulated person clicked where the model abstained or stated a confidence below 0.6. This loop with Opus 5.6 reached an APP of 92.2 (95\% interval 89.3 to 94.7) in four sessions on the eight neurons with an independent reference. It used eight human starting points and one click of the simulated person. In the test of the model alone, where it clicked directly, it reached 93.8 with two human starting points. As the plan asked, we also applied the rule that flags disagreement (Supplementary Table~7) to the stored tracks of 24 targets from the same loop with Opus 5.5 and with Haiku 5.5. The rule flagged all eight targets that Opus 5.5 had lost and three others, two of which Haiku 5.5 had lost. The deposited scores hold these results, with the centring and the ranking of trackers for the stored tracks.

\note{6}{Settings of the classical trackers}

Each of the eight trackers that we ran started at the person's first click or, for targets without one, at the reference position in the first frame. We did not correct these trackers or tune any of their settings. From the stored outputs of TrackMate and LocoTrack, we took the track closest to that start, if it lay within one target width. We matched the three tracks of SLEAP to the organs by their smallest distance to the reference in the first five frames. From the automatic tracks that come with the open recording, we took the one that started closest to the cell, if it started within one target width. Where this track divided, we scored the branch with the most frames on the right cell. Dense inverse search used the medium preset of OpenCV. Farneb\"ack flow used a pyramid scale of 0.5, three levels, a window of 15 pixels, three iterations, a neighbourhood of 5 pixels and a standard deviation of 1.2. Pyramidal Lucas--Kanade and multiple-instance learning used the default values of OpenCV. The templates and the box of multiple-instance learning had the patch width of Supplementary Table~10. Template matching searched all positions within the close-up and took the one with the highest normalized cross-correlation. The nearest-spot tracker moved to the nearest extremum of the difference-of-Gaussians filter if it lay within one target width, and otherwise stayed in place. The nearest-spot rule and the centring use the same filter. This filter subtracts the image blurred with a Gaussian of 0.57 target widths (standard deviation) from the image blurred with a Gaussian of 0.35 target widths, and an extremum is the strongest response in a square about one target width wide. Only the centring placed the extremum between pixels, by a parabola through the neighbouring pixels. Phase correlation compared consecutive frames under a Hann window, in a square one pixel narrower than panels 1 to 3 of the model's view (Supplementary Fig.~1).

\begin{table}[htbp]
\caption{\textbf{Settings per recording.} All widths are in pixels of the recording. Target, the target width; panels, the widths of the panels in Supplementary Fig.~1. Patch, the image square that the template rule compares. Contrast, whether the filters look for bright spots, dark spots or both. Click interval, number of frames between two clicks in the tests of the model alone; on Sperm QPM, the model clicked only at the person's frames. The settings of the C2C12 cells scale with the target width as on Freely swimming \clytia{}. On Homeostatic \clytia{}, the program computed optical flow at a quarter of the resolution while the model worked, so the views and the distance before the click refer to the track at that resolution. We rebuilt the scored tracks with flow at full resolution.}
\small\centering\begin{tabular}{@{}lccccccc@{}}
\toprule
Recording & Target & Panels 1 to 3 & Panel 4, wide view & Panel 5, close-up & Patch & Contrast & Click interval \\
\midrule
Neural & 4 & 65 & 129 & 31 & 9 & bright & 20 \\
Pinned & 4 & 41 & 81 & 21 & 9 & dark & 10 \\
Homeostatic & 40 & 513 & 1,025 & 321 & 65 & bright & 4 \\
Freely swimming & 12 & 129 & 257 & 81 & 21 & dark & 4 \\
Sperm QPM & 12 & 129 & 257 & 81 & 21 & both & -- \\
C2C12 cells & 13 & 139 & 277 & 87 & 23 & dark & 10 \\
\bottomrule
\end{tabular}

\end{table}

\renewcommand{\bibnumfmt}[1]{#1.}
\providecommand{\bibcommenthead}{}
\renewcommand{\bibsection}{\subsection*{Supplementary references}}\renewcommand{\bibfont}{\small}\setlength{\bibsep}{1pt}